\documentclass[letterpaper]{article}
\usepackage[preprint]{aaai2027}
\usepackage[hyphens]{url}
\usepackage{graphicx}
\usepackage{natbib}
\usepackage{caption}
\usepackage{algorithm}
\usepackage{algorithmic}

\usepackage{newfloat}
\usepackage{listings}
\DeclareCaptionStyle{ruled}{labelfont=normalfont,labelsep=colon,strut=off}
\floatstyle{ruled}
\newfloat{listing}{tb}{lst}{}
\floatname{listing}{Listing}

\usepackage{booktabs}

\usepackage{amsmath,amssymb}
\newcommand{\method}{\textsc{VISTA}}
\newcommand{\ird}{\textsc{IRD}}
\newcommand{\cmr}{\textsc{CMR}}
\newcommand{\R}{\mathbb{R}}
\newcommand{\Iset}{\mathcal{I}}

\title{Hypergraph Few-Shot Learning with Vertex-Hyperedge Incidence \\ Diagnosis and Risk-Conditioned Propagation}
\author{
    Renchu Guan\textsuperscript{\rm 1},
    Kai Zhang\textsuperscript{\rm 2},
    Yongrui Huang\textsuperscript{\rm 1},
    Haoye Ma\textsuperscript{\rm 1},
    Wei Pang\textsuperscript{\rm 3},\\
    Fausto Giunchiglia\textsuperscript{\rm 4},
    Xiaosong Han\textsuperscript{\rm 1}\corresponding,
    Xiaoyue Feng\textsuperscript{\rm 1}\corresponding,
    Yonghao Liu\textsuperscript{\rm 1}\corresponding
}
\affiliations{
    \textsuperscript{\rm 1}Key Laboratory of Symbolic Computation and Knowledge Engineering of the Ministry of Education,\\
    College of Computer Science and Technology, Jilin University\\
    \textsuperscript{\rm 2}College of Software, Jilin University\\
    \textsuperscript{\rm 3}School of Mathematical and Computer Sciences, Heriot-Watt University\\
    \textsuperscript{\rm 4}Department of Information Engineering and Computer Science, University of Trento\\
    \{guanrenchu, hanxiaosong, fengxy, yonghao\}@jlu.edu.cn,
    \{zhangkai25, huangyr25, mahy2123\}@mails.jlu.edu.cn,\\
    w.pang@hw.ac.uk,
    fausto.giunchiglia@unitn.it
}

\copyrighttext{\phantom{Copyright (g)}\\\phantom{Copyright (g)}}

\begin{document}

\maketitle

\begin{abstract}
Hypergraph few-shot learning has attracted increasing attention for its ability to exploit higher-order relational structures under limited labeled data. Despite recent advances in hypergraph neural networks, several challenges remain. Existing approaches often rely on message passing in two stages without explicitly modeling propagation risks at the vertex--hyperedge incidence level. With scarce vertex labels, it is therefore difficult to determine how individual incidences should contribute to reliable predictions. Moreover, because incidences contribute to shared hyperedge representations, a locally adverse interaction can affect multiple connected vertices, while directly suppressing or removing suspicious incidences may inadvertently discard informative higher-order dependencies. Our counterfactual analysis with frozen models reveals substantial heterogeneity in the local effects of individual incidences, while removing a single incidence does not, on average, reduce local prediction loss. To address these challenges, we propose \textbf{VISTA}, a hypergraph few-shot learning framework with \textbf{V}ertex-Hyperedge \textbf{I}ncidence Diagno\textbf{S}is and Risk-Condi\textbf{T}ioned Prop\textbf{A}gation. Without altering the observed topology, VISTA explicitly models propagation risks at the incidence level. It leverages complementary contextual information within and across hyperedges to assess these risks, jointly constrains bidirectional propagation, and adaptively integrates the vanilla propagation path with a risk-conditioned corrective path. Extensive experiments demonstrate that VISTA achieves the best average rank across benchmarks and exhibits improved robustness to both random and adversarial incidence rewiring.

\end{abstract}

\begin{links}
    \link{Code}{https://github.com/KEAML-JLU/VISTA}
\end{links}

\section{Introduction}

\begin{figure}[!t]
    \centering
    \includegraphics[width=\columnwidth]{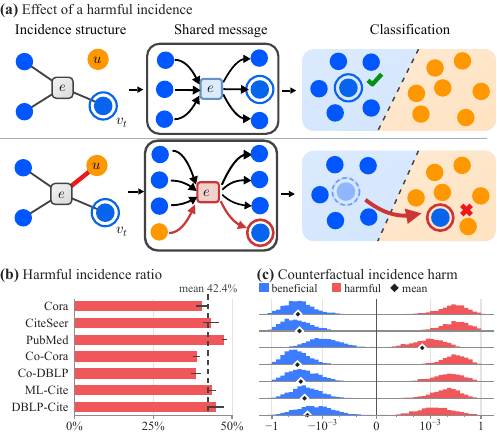}
    \caption{Propagation effects of individual incidences.
(a) Through the shared message of $e$, a harmful incidence $(u,e)$ shifts $v_t$ toward the region of an incorrect class.
(b) Ratio of harmful incidences, which increase the local prediction loss.
(c) Distribution of counterfactual incidence harm on a signed logarithmic scale; diamonds denote means.}
    \label{fig:motivation}
\end{figure}

Hypergraphs provide a natural representation for higher-order relations by allowing a hyperedge to connect an arbitrary number of vertices \citep{feng2019hgnn, liu2026high}. They have been widely used to model group interactions in citation and coauthorship networks, recommender systems, and biological systems \citep{kim2024survey}.
Compared with general hypergraph node classification, only a small number of studies have directly examined few-shot node classification on hypergraphs \citep{bae2025zen}. In this setting, the goal is to predict unlabeled vertices when only a few labeled examples are available for each class. Higher-order relations can supplement sparse supervision, but they also make predictions sensitive to the reliability of individual vertex--hyperedge incidences. Because each incidence contributes to a shared hyperedge representation, a locally adverse interaction may affect multiple connected vertices.

Existing hypergraph neural networks (HGNNs) based on message passing use observed incidences as propagation routes but do not introduce an explicit variable for incidence reliability \citep{dong2020hnhn,bai2021hcha,huang2021unignn,chien2022allset,wang2023edhnn}. Attention or expressive aggregation can assign different weights to local messages, but message importance does not necessarily reflect incidence reliability. This distinction is particularly important under few-shot supervision, where sparse vertex labels cannot directly characterize the effects of numerous local incidences. As illustrated in Figure~\ref{fig:motivation}(a), a harmful incidence may shift a target representation toward the region of an incorrect class through shared propagation. Figure~\ref{fig:motivation}(b) further shows that incidences with positive counterfactual harm occur consistently across the seven examined datasets with a frozen model. This leads to our first question:
\textit{How can the propagation risk of each incidence be identified with only a few labeled vertices?}

Risk estimation alone does not determine how propagation should be adjusted. Directly removing suspicious incidences may discard useful higher-order relations when their adverse effects are local or uncertain. As Figure~\ref{fig:motivation}(c) shows, our counterfactual analysis with a frozen model reveals heterogeneous local effects across incidences, while deleting a single incidence is not beneficial on average under the tested protocol. These observations motivate selective, continuous regulation that keeps every observed incidence. Moreover, each incidence participates in both aggregation from vertices to hyperedges and dissemination from hyperedges to vertices. This raises a second question:
\textit{How can incidence risks regulate the complete bidirectional propagation path without discarding the observed topology?}

To address these questions, we propose \textbf{VISTA}, a hypergraph few-shot learning framework with \textbf{V}ertex-Hyperedge \textbf{I}ncidence Diagno\textbf{S}is and Risk-Condi\textbf{T}ioned Prop\textbf{A}gation. Its Incidence Risk Diagnosis (IRD) estimates incidence risk from two complementary contexts. The Primal leave-one-out view measures the compatibility between a target vertex and the remaining members of its hyperedge, whereas the Dual hyperedge context view compares the current hyperedge with other hyperedges incident to the same vertex. View fusion combines the two estimates while accounting for context availability, uncertainty, and disagreement. Because direct annotations of incidence risk are unavailable, we train
the diagnostic heads using synthetic incidence corruptions and a
detection loss weighted for class imbalance.

VISTA further introduces Credibility-Mass Repair (CMR), which converts the estimated risks into continuous incidence credibility and hyperedge message control. These signals jointly regulate propagation from vertices to hyperedges and from hyperedges to vertices without deleting observed incidences or reconstructing the topology. The vanilla Base Propagation Path is retained and combined with the Risk-Conditioned Corrective Path through Adaptive Base--Repair Fusion, allowing the repaired representation to serve as a controlled correction when risk diagnosis is uncertain. Incidence risk therefore acts as an explicit intermediate variable connecting the diagnosis of individual incidences with propagation on the preserved topology.

Our contributions are summarized as follows:

\begin{itemize}
    \item Motivated by counterfactual analysis, we propose VISTA for few-shot hypergraph node classification, estimating incidence risks from Primal and Dual contexts through view fusion and synthetic supervision.

    \item We develop Credibility-Mass Repair and Adaptive Base--Repair Fusion to regulate both directions of propagation while preserving the observed hypergraph topology.

    \item Extensive experiments on ten benchmarks demonstrate the effectiveness of VISTA in few-shot node classification and its improved robustness to incidence perturbations.
\end{itemize}

\section{Related Work}

\noindent\textbf{Hypergraph Representation Learning.}
Hypergraph neural networks capture higher-order relations by propagating messages from vertices to hyperedges and back.
HGNN \citep{feng2019hgnn} extends spectral convolution to hypergraphs.
HCHA \citep{bai2021hcha} introduces attention over local
vertex--hyperedge interactions, while AllSet \citep{chien2022allset} formulates
the two propagation stages as multiset functions. Methods centered on incidences
further model individual vertex--hyperedge pairs. HNN
\citep{aponte2022hnn} learns vertex embeddings that depend on the hyperedge, and
CoNHD \citep{zheng2025conhd} jointly represents vertices and
hyperedges. Unlike these representation models, VISTA introduces an explicit incidence risk variable and uses it to control both propagation directions.

\noindent\textbf{Few-Shot Learning.}
Graph few-shot learning commonly relies on meta-learning or metric learning \cite{liu2022few, liu2025enhancing}.
Meta-GNN \citep{zhou2019metagnn} adapts model parameters across node classification
tasks, while GPN \citep{ding2020gpn} learns class prototypes on attributed
networks. Direct studies of few-shot node classification on hypergraphs remain limited.
ZEN \citep{bae2025zen} proposes propagation without learnable parameters that accounts for
redundancy in few-shot hypergraph node classification. In contrast, VISTA
focuses on the reliability of learned higher-order propagation and explicitly
diagnoses and regulates locally adverse incidences.

\noindent\textbf{Robust Hypergraph Learning.}
Hypergraph Structure Learning \citep{cai2022hsl} and
DeepHGSL \citep{zhang2022deephgsl} improve robustness by refining or reconstructing
the observed topology. HeIHNN \citep{ye2024heihnn} identifies abnormal
members by modeling interactions between hyperedges. VISTA instead retains the
observed incidence structure and performs continuous risk-conditioned
regulation, while Adaptive Base--Repair Fusion preserves the original
propagation signal under uncertain few-shot supervision.

\section{Preliminary}

\begin{figure*}[t]
    \centering
    \includegraphics[width=0.95\textwidth]{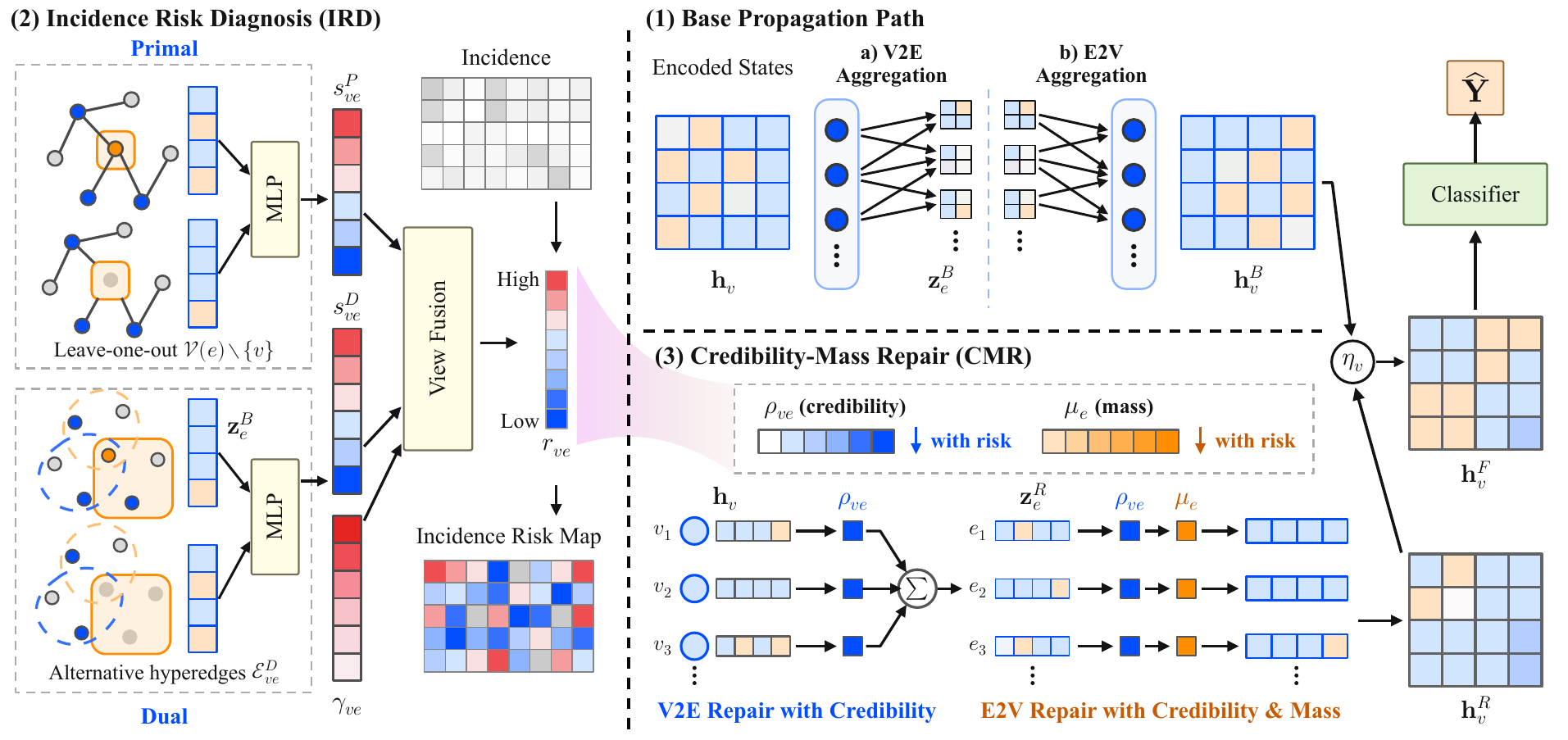}
    \caption{Overview of \method{}. The Base Propagation Path first produces base hyperedge states $\mathbf z_e^B$ and base vertex representations $\mathbf h_v^B$. \ird{} then diagnoses incidence risks from Primal and Dual contexts, with the Dual view using these base hyperedge states. \cmr{} applies the incidence credibility $\rho_{ve}$ in both propagation directions and the hyperedge mass $\mu_e$ in the E2V direction, and Adaptive Base--Repair Fusion combines $\mathbf h_v^B$ and the repaired representation $\mathbf h_v^R$.}
    \label{fig:overview}
\end{figure*}

\subsection{Problem Formulation}

An attributed hypergraph has a vertex set $\mathcal{V}$ with $N=|\mathcal{V}|$, a hyperedge set $\mathcal{E}$ with $M=|\mathcal{E}|$, and a feature matrix $\mathbf{X}\in\R^{N\times d_0}$. Its observed incidences form the set
\begin{equation}
\Iset=\{(v,e)\in\mathcal{V}\times\mathcal{E}\mid v\in e\},
\end{equation}
whose matrix form is the incidence matrix $\mathbf{H}\in\{0,1\}^{N\times M}$. We write $\mathcal{E}(v)=\{e\mid(v,e)\in\Iset\}$ for the hyperedges incident to $v$ and $\mathcal{V}(e)=\{v\mid(v,e)\in\Iset\}$ for the members of $e$. We write $\sigma$ for the sigmoid and $\odot$ for the elementwise product; averages over an empty set are zero.

Each vertex has a label $y_v\in\{1,\ldots,C\}$. We study $K$-shot hypergraph node classification, where each class contributes exactly $K$ labeled vertices to $\mathcal{V}_{\mathrm{tr}}$, a small disjoint subset forms $\mathcal{V}_{\mathrm{val}}$, and the remaining vertices form $\mathcal{V}_{\mathrm{te}}$. The setting is transductive: the complete features and observed hypergraph are available during training and inference, while only training labels are used for optimization.

A hypergraph model maps $\mathbf{X}$ and $\Iset$ to the predicted class distributions $\widehat{\mathbf{Y}}\in[0,1]^{N\times C}$, is optimized using
\begin{equation}
\mathcal{L}_{\mathrm{cls}}
=-\frac{1}{|\mathcal{V}_{\mathrm{tr}}|}
\sum_{v\in\mathcal{V}_{\mathrm{tr}}}\log\widehat{\mathbf{Y}}_{v,y_v},
\end{equation}
and predicts the most probable class for each $v\in\mathcal{V}_{\mathrm{te}}$. Our goal is to identify the propagation risk of each incidence under few-shot supervision and use it to improve higher-order representation learning.

\subsection{Counterfactual Analysis of Incidence Reliability}

We conduct an offline counterfactual analysis on seven datasets. Among the
sampled incidences, 38.42\%--47.46\% increase the local prediction loss, with
an average harmful incidence ratio of 42.43\%. This result reveals substantial
heterogeneity in the propagation effects of individual vertex--hyperedge
incidences.

Meanwhile, the average counterfactual effect remains beneficial, indicating
that the observed hypergraph structure is informative overall. Directly
removing suspicious incidences may therefore discard useful higher-order
relations. Moreover, the frequency and magnitude of harmful effects capture
different aspects of propagation risk, making reliability difficult to infer
from structure or a single local signal alone.

These observations motivate risk estimation at the incidence level and continuous
risk-conditioned regulation on the observed topology. VISTA further
retains a base propagation path to preserve useful higher-order information
while suppressing locally adverse propagation. The complete diagnostic
protocol and the statistics of each dataset are provided in Appendix~A.

\section{Method}

\subsection{Framework Overview}

\method{} estimates a propagation risk for each observed incidence and uses it to regulate propagation through that incidence. The design follows three observations of the counterfactual analysis in the Preliminary section: propagation effects vary across single incidences, the observed structure is informative overall, and reliability is hard to infer from a single local signal. As shown in Figure~\ref{fig:overview}, \method{} has four components. The Base Propagation Path propagates through all incidences as observed and keeps the informative structure.  \ird{} scores each incidence against two complementary local contexts.  \cmr{} turns the scores into continuous controls of both propagation directions on a Risk-Conditioned Corrective Path. Adaptive Base--Repair Fusion interpolates between the base and repaired states using a vertex-specific gate. Superscripts identify the source of each quantity: $B$ and $R$ denote the base and corrective paths, $F$ their fused output, and $P$ and $D$ the Primal and Dual views. Appendix~B gives the full equations and all hyperparameter values.

\subsection{Base Propagation Path}

The base path is a standard attention layer that propagates through every observed incidence without risk adjustment, aggregating in two stages. An MLP encoder with layer normalization (LN), GELU, and dropout maps the features of $v$, after feature dropout, to the hidden state $\mathbf h_v$. In the stage from vertices to hyperedges (V2E), each hyperedge aggregates its members,
\begin{equation}
\mathbf z_e^B=\textstyle\sum_{v\in\mathcal V(e)}\alpha^B_{ve}\mathbf h_v,
\label{eq:base-path}
\end{equation}
with attention weights $\alpha^B_{ve}$ softmax normalized over $\mathcal V(e)$ from learned scores of $\mathbf h_v$. In the hyperedge-to-vertex (E2V) stage, we apply a softmax over $\mathcal E(v)$ to the learned scores of $(\mathbf h_v,\mathbf z_e^B)$ to obtain $\beta^B_{ve}$. Both paths share the message transform $\mathbf W$. Each vertex receives the messages $\mathbf m^B_{ve}=\beta^B_{ve}\mathbf W\mathbf z_e^B$ from its incident hyperedges and applies a residual update
\begin{equation}
\mathbf h_v^B=\mathrm{GELU}\big(\mathrm{LN}\big(\mathbf h_v+\mathrm{Dropout}\big(\textstyle\sum_{e\in\mathcal E(v)}\mathbf m^B_{ve}\big)\big)\big).
\label{eq:base-e2v}
\end{equation}
The softmax gives every observed incidence a positive weight, so locally adverse incidences also enter both base representations.

\subsection{Incidence Risk Diagnosis}

\ird{} measures how consistent each incidence is with its local structure: $(v,e)$ is suspicious when $v$ disagrees with the other members of $e$, or when $e$ disagrees with the other hyperedges of $v$. The two conditions are scored in separate views that cover each other's missing contexts; the Dual context, for example, is absent for every vertex of degree one. Both views compare a state $\mathbf h$ with a context $\mathbf c$ through the pair descriptor $\varphi(\mathbf h,\mathbf c)=\mathrm{concat}(\mathbf h,\mathbf c,|\mathbf h-\mathbf c|,\mathbf h\odot\mathbf c)$. Their combination is the incidence risk $r_{ve}\in[0,1]$, which sets how strongly \cmr{} attenuates $(v,e)$.

\noindent\textbf{Primal Leave-One-Out View.}
When $e$ has other members, the Primal context $\mathbf c^P_{ve}$ is the mean of $\mathbf h_u$ over $u\in\mathcal V(e)\setminus\{v\}$, and an MLP $f_P$ gives the Primal score
\begin{equation}
s^P_{ve}=\sigma\big(f_P(\varphi(\mathbf h_v,\mathbf c^P_{ve}))\big).
\label{eq:primal-risk}
\end{equation}
The context leaves $v$ out because including it would shrink the difference between $v$ and the mean by the factor $(|\mathcal V(e)|-1)/|\mathcal V(e)|$, halving it when $|\mathcal V(e)|=2$.

\noindent\textbf{Dual Hyperedge Context View.}
The alternatives $\mathcal E^D_{ve}$ of $(v,e)$ are the hyperedges of $v$ other than $e$ that have at least two members. When $\mathcal E^D_{ve}$ is nonempty, the Dual context $\mathbf c^D_{ve}$ is the mean of $\mathbf z_{e'}^B$ over $e'\in\mathcal E^D_{ve}$, and an MLP $f_D$ gives the Dual score
\begin{equation}
s^D_{ve}=\sigma\big(f_D(\varphi(\mathbf z_e^B,\mathbf c^D_{ve}))\big).
\label{eq:dual-risk-score}
\end{equation}
Its confidence $\gamma_{ve}\in[0,1]$ grows with the number of alternatives, decays when their states spread around $\mathbf c^D_{ve}$, and is zero when $\mathcal E^D_{ve}$ is empty.

\noindent\textbf{View Fusion.}
The Primal score is the default. A small head uses the two scores, the degree of $v$, and the size of $e$ to determine the Dual weight $\omega_{ve}\in[0,\omega_{\max}\gamma_{ve}]$. The upper bound is the Dual fusion cap $\omega_{\max}$ scaled by the confidence $\gamma_{ve}$. A learned vertex scale $\kappa_v\in[0.2,1]$, computed from $\mathbf h_v$ and the vertex averages of the two scores, their gap, and $\gamma_{ve}$, then gives the incidence risk
\begin{equation}
r_{ve}=\kappa_v\big[(1-\omega_{ve})s^P_{ve}+\omega_{ve}s^D_{ve}\big].
\label{eq:incidence-risk}
\end{equation}
When $e$ has no other member, only the Dual score is available and $r_{ve}=0.2\kappa_v\gamma_{ve}s^D_{ve}$, so an incidence with neither context has $r_{ve}=0$. The vertex risk $r_v$ averages $r_{ve}$ over $\mathcal E(v)$.

\noindent\textbf{Synthetic Corruption Supervision.}
The detectors learn from incidences whose context is known to be corrupted. At every training epoch, disjoint pairs of incidences $(v,e)$ and $(v',e')$ with $v\neq v'$ and $e\neq e'$ exchange vertices, becoming $(v',e)$ and $(v,e')$, whenever neither new membership already exists. About 10\% of the incidences, and at most 4{,}096, change. Swaps preserve all vertex degrees and hyperedge sizes, so the detectors learn to identify changed incidences from their feature context. These incidences are the positive examples for $\mathcal L_{\mathrm{det}}$. Even a clear mismatch with the local context may have little effect on prediction. We therefore train the heads for $\omega_{ve}$ and $\kappa_v$ only through the prediction losses. Once repair and fusion begin, these gradients reach all diagnostic heads.

\subsection{Credibility-Mass Repair}

The counterfactual analysis shows that the observed structure helps on average while many single incidences are locally adverse. \cmr{} therefore attenuates risky incidences continuously on the observed support through three controls: the action $a_{ve}$ moves the message of $(v,e)$ away from its base form, the credibility $\rho_{ve}$ reweights $(v,e)$ in both directions, and the hyperedge mass $\mu_e$ scales the total strength of the messages of $e$, which renormalized weights cannot change.

\noindent\textbf{Repair Action.}
Let $\sigma_a$ and $\sigma_\eta$ denote sigmoids with a fixed threshold and temperature. With the action cap $a_{\max}\in[0,1]$,
\begin{equation}
a_{ve}=a_{\max}\,q_e\,\sigma_a(r_{ve}).
\label{eq:repair-action}
\end{equation}
We keep $a_{ve}=0$ for 20 epochs while the detectors train, then increase its warmup multiplier linearly to one over 40 epochs. The regime gate $q_e\in[0,1]$ allows stronger repair on coherent hyperedges, where downweighting an outlier helps preserve the signal shared by the other members. Its fixed term decreases with dispersion around $\mathbf z_e^B$. A bounded learned term adjusts the gate using dispersion, mean risk, and hyperedge size.

\noindent\textbf{Incidence Credibility and Hyperedge Mass.}
With $\rho_0\in[0,1)$, so that $1-\rho_0$ sets the attenuation strength,
\begin{equation}
\rho_{ve}=1-(1-\rho_0)\,a_{ve}\,\widetilde\gamma_{ve},
\label{eq:credibility-mass}
\end{equation}
where $\widetilde\gamma_{ve}=0.25+0.75\gamma_{ve}$, computed without gradient, makes attenuation strongest when a high action is backed by a confident Dual context. We pool the badness scores $b_{ve}=0.6\,a_{ve}\widetilde\gamma_{ve}$ of the members of $e$ to obtain its mass $\mu_e$,
\begin{equation}
\mu_e=1-\operatorname{Pool}_{v\in\mathcal V(e)}b_{ve},
\label{eq:hyperedge-mass}
\end{equation}
where Pool is a fixed weighted sum of the mean, root mean square, and maximum. Under the reported settings, $\rho_{ve}\geq0.79$ and $\mu_e\geq0.73$.

\noindent\textbf{Risk-Conditioned Corrective Path.}
In its V2E stage, the corrective path reweights hyperedge members by credibility before renormalizing over $\mathcal V(e)$:
\begin{equation}
\mathbf z_e^R=\textstyle\sum_{v\in\mathcal V(e)}\alpha^R_{ve}\mathbf h_v,
\qquad \alpha^R_{ve}\propto\alpha^B_{ve}\rho_{ve}.
\label{eq:repair-v2e}
\end{equation}
Its E2V stage evaluates the E2V scores on $(\mathbf h_v,\mathbf z_e^R)$ and renormalizes their softmax weights, multiplied by $\rho_{ve}$, over $\mathcal E(v)$ into $\beta^R_{ve}$. The action moves each message toward one reweighted by credibility and scaled by mass:
\begin{equation}
\mathbf m^R_{ve}=(1-a_{ve})\mathbf m^B_{ve}+a_{ve}\beta^R_{ve}\mu_e\mathbf W\mathbf z_e^R,
\label{eq:repaired-propagation}
\end{equation}
and the repaired representation $\mathbf h_v^R$ applies the update of Eq.~\eqref{eq:base-e2v} to the messages $\mathbf m^R_{ve}$. Incidences with low risk keep messages close to their base form. All coefficients are defined on $\mathcal I$, so \cmr{} regulates propagation on the observed support.

Consider a vertex $v$ that belongs to a single hyperedge $e$. The E2V attention weight of $e$ at $v$ is one on both paths, regardless of the credibility of $(v,e)$. Suppose also that all members of $e$ have the same credibility. This common factor cancels when we normalize the V2E weights in Eq.~\eqref{eq:repair-v2e}, so the two paths produce the same hyperedge state. In this case, Eq.~\eqref{eq:repaired-propagation} scales the base message by $1-a_{ve}(1-\mu_e)$. Without the mass term, even a large repair action would leave the message unchanged.

\subsection{Adaptive Base--Repair Fusion}

The fusion gate admits the repaired state at each vertex according to the evidence for a correction:
\begin{equation}
\begin{gathered}
\mathbf h_v^F=(1-\eta_v)\mathbf h_v^B+\eta_v\mathbf h_v^R,\\
\eta_v=\eta_{\max}\,\sigma_\eta(r_v)\,g_v.
\end{gathered}
\label{eq:fusion-gate}
\end{equation}
The support factor $g_v\in(0,1]$ increases with the transport confidence of $v$ and the agreement between its Primal and Dual scores. Transport confidence measures the support $v$ receives from its other hyperedges. Each contributes more when its repaired E2V coefficient is large, its mean risk is low, and its state aligns with $\mathbf h_v$. We set $\eta_v=0$ for the first 20 epochs, then increase its warmup multiplier linearly to one over 30 epochs. The Base--Repair fusion cap $\eta_{\max}$ leaves the base state a weight of at least $1-\eta_{\max}$, which anchors the fused state to the observed structure.

\subsection{Model Optimization}

A shared linear classifier maps $\mathbf h_v^F$, $\mathbf h_v^B$, and $\mathbf h_v^R$ to logits. $\mathcal L_{\mathrm{cls}}$ is the cross entropy of the fused logits on $\mathcal V_{\mathrm{tr}}$, and $\mathcal L_{\mathrm{aux}}$ is the sum of the cross entropies of the base and repaired logits. On the corrupted graph, $\mathcal L_{\mathrm{det}}$ is the binary cross entropy of $s^P_{ve}$ and $s^D_{ve}$ against the swap labels, averaged over the available views, with greater weight on changed incidences. This loss also trains the encoder and, through the Dual score, the base path's V2E attention. For the distillation loss $\mathcal L_{\mathrm{cf}}$, the base path on the clean graph serves as the teacher and the corrective path on the corrupted graph as the student. We hold the teacher predictions fixed and compute $\operatorname{KL}(\text{teacher}\,\Vert\,\text{student})$ at temperature~2. We include labeled and unlabeled vertices with base confidence of at least 0.55, or all vertices if none meet the threshold. The objective is
\begin{equation}
\mathcal L=\mathcal L_{\mathrm{cls}}
+\lambda_{\mathrm{det}}\mathcal L_{\mathrm{det}}
+\lambda_{\mathrm{cf}}\mathcal L_{\mathrm{cf}}
+\lambda_{\mathrm{aux}}\mathcal L_{\mathrm{aux}},
\label{eq:total-objective}
\end{equation}
with nonnegative weights. We use synthetic corruption only during training. At inference, the classifier uses the fused vertex states on the observed hypergraph.

\section{Experiments}

\FloatBarrier

\subsection{Experimental Setup}

\noindent\textbf{Datasets.}
We evaluate \method{} on ten hypergraph benchmarks spanning citation,
cocitation, coauthorship, product, and 3D vision domains: \textbf{Cora},
\textbf{CiteSeer}, \textbf{PubMed}, \textbf{Cora-ML-Cite},
\textbf{DBLP-Cite}, \textbf{Coauthor-Cora}, \textbf{Coauthor-DBLP}, and
\textbf{Amazon}. The benchmark versions and preprocessing of these datasets
follow DHG-Bench where applicable \citep{li2026dhgbench}. We additionally use
\textbf{ModelNet40} \citep{wu2015shapenets} and \textbf{NTU2012}
\citep{chen2003ntu,feng2019hgnn}; the latter follows the hypergraph construction
used by HGNN\@. Table~\ref{tab:dataset-statistics} reports the statistics used in
our experiments.

\begin{table}[!ht]
\centering
\scriptsize

\setlength{\tabcolsep}{2.7pt}
\renewcommand{\arraystretch}{1.08}
\resizebox{\columnwidth}{!}{%
\begin{tabular}{lccccccc}
\toprule
Dataset & $N$ & $M$ & $|\mathcal I|$ & $d_0$ & $C$ & $\overline{|\mathcal V(e)|}$ & $\overline{|\mathcal E(v)|}$ \\
\midrule
Cora & 2,708 & 1,579 & 4,786 & 1,433 & 7 & 3.03 & 1.77 \\
CiteSeer & 3,312 & 1,079 & 3,453 & 3,703 & 6 & 3.20 & 1.04 \\
PubMed & 19,717 & 7,963 & 34,629 & 500 & 3 & 4.35 & 1.76 \\
Coauthor-Cora & 2,708 & 1,072 & 4,585 & 1,433 & 7 & 4.28 & 1.69 \\
Coauthor-DBLP & 41,302 & 22,363 & 99,561 & 1,425 & 6 & 4.45 & 2.41 \\
Cora-ML-Cite & 2,995 & 1,691 & 7,269 & 2,879 & 7 & 4.30 & 2.43 \\
DBLP-Cite & 17,716 & 12,723 & 100,380 & 1,639 & 4 & 7.89 & 5.67 \\
Amazon & 22,299 & 2,090 & 6,486 & 111 & 5 & 3.10 & 0.29 \\
ModelNet40 & 12,311 & 12,311 & 61,555 & 100 & 40 & 5.00 & 5.00 \\
NTU2012 & 2,012 & 2,012 & 10,060 & 100 & 67 & 5.00 & 5.00 \\
\bottomrule
\end{tabular}%
}

\caption{Statistics of the ten evaluated datasets. $N$, $M$, and $|\mathcal I|$ denote the numbers of vertices, hyperedges, and observed incidences; $d_0$ and $C$ denote the feature dimension and number of classes; the last two columns give the average hyperedge size and the average vertex incidence degree.}
\label{tab:dataset-statistics}

\end{table}

\begin{table*}[!t]
\centering

\fontsize{7}{7.5}\selectfont
\renewcommand{\arraystretch}{0.92}
\setlength{\tabcolsep}{4pt}
\begin{tabular}{lccccccccccc}
\toprule
Method & Cora & CiteSeer & PubMed & Co-Cora & Co-DBLP & ML-Cite & DBLP-Cite & ModelNet40 & Amazon & NTU2012 & Rank \\
\midrule
HGNN & $43.8_{\pm 4.4}$ & $33.1_{\pm 6.4}$ & $53.9_{\pm 6.6}$ & $48.6_{\pm 4.1}$ & $78.0_{\pm 1.5}$ & $48.4_{\pm 7.2}$ & $64.2_{\pm 2.3}$ & $93.6_{\pm 0.2}$ & $19.8_{\pm 1.2}$ & $82.9_{\pm 0.6}$ & 8.40 \\
HyperGCN & $42.0_{\pm 5.3}$ & $31.6_{\pm 2.7}$ & $41.7_{\pm 11.2}$ & $49.9_{\pm 3.9}$ & $60.0_{\pm 10.5}$ & $39.9_{\pm 5.7}$ & $47.9_{\pm 7.8}$ & $68.3_{\pm 7.4}$ & $19.8_{\pm 0.9}$ & $57.6_{\pm 3.0}$ & 14.30 \\
HNHN & $40.4_{\pm 3.2}$ & $34.8_{\pm 5.4}$ & $51.5_{\pm 5.3}$ & $42.1_{\pm 3.9}$ & $42.8_{\pm 8.5}$ & $37.1_{\pm 4.7}$ & $36.2_{\pm 12.0}$ & $70.8_{\pm 33.4}$ & $17.6_{\pm 1.9}$ & $75.3_{\pm 0.7}$ & 15.10 \\
HCHA & $41.6_{\pm 5.1}$ & $32.6_{\pm 6.2}$ & $55.5_{\pm 4.8}$ & $45.3_{\pm 4.1}$ & \underline{$78.5_{\pm 2.7}$} & $47.7_{\pm 6.6}$ & $61.6_{\pm 2.0}$ & $94.5_{\pm 0.2}$ & $19.9_{\pm 0.9}$ & $83.2_{\pm 0.8}$ & 8.65 \\
UniGCNII & $49.6_{\pm 4.0}$ & $40.3_{\pm 4.0}$ & \underline{$60.4_{\pm 3.3}$} & $54.4_{\pm 3.8}$ & $71.5_{\pm 7.2}$ & \underline{$51.2_{\pm 3.5}$} & $64.0_{\pm 4.3}$ & $95.9_{\pm 0.5}$ & $19.6_{\pm 5.2}$ & $83.7_{\pm 1.3}$ & 4.90 \\
\midrule
AllSetTransformer & $46.6_{\pm 2.4}$ & $36.2_{\pm 3.2}$ & $57.5_{\pm 3.9}$ & $51.6_{\pm 2.4}$ & $68.3_{\pm 2.5}$ & $39.4_{\pm 6.4}$ & $56.7_{\pm 2.8}$ & $94.2_{\pm 0.6}$ & $21.3_{\pm 2.6}$ & $82.7_{\pm 1.7}$ & 7.10 \\
AllDeepSets & $32.9_{\pm 6.1}$ & $28.7_{\pm 5.6}$ & $55.1_{\pm 1.2}$ & $46.5_{\pm 6.4}$ & $69.2_{\pm 3.3}$ & $37.7_{\pm 10.9}$ & $60.1_{\pm 4.4}$ & $92.5_{\pm 1.0}$ & \underline{$23.1_{\pm 3.3}$} & $77.8_{\pm 3.1}$ & 11.10 \\
HyperND & $38.6_{\pm 2.9}$ & $33.4_{\pm 3.6}$ & $54.4_{\pm 4.0}$ & $40.5_{\pm 3.4}$ & $56.3_{\pm 4.0}$ & $38.7_{\pm 2.7}$ & $43.6_{\pm 8.0}$ & $89.0_{\pm 1.4}$ & $19.4_{\pm 7.2}$ & $79.9_{\pm 1.4}$ & 13.60 \\
EHNN & $23.5_{\pm 5.3}$ & $22.7_{\pm 3.4}$ & $45.4_{\pm 14.0}$ & $20.1_{\pm 13.6}$ & $40.0_{\pm 16.1}$ & $26.7_{\pm 7.8}$ & $34.8_{\pm 12.5}$ & - & {\boldmath$23.2_{\pm 2.3}$} & - & 16.00 \\
LEGCN & $39.8_{\pm 1.8}$ & $35.7_{\pm 2.0}$ & $55.7_{\pm 4.4}$ & $39.8_{\pm 2.3}$ & $50.1_{\pm 3.3}$ & $38.6_{\pm 4.6}$ & $41.7_{\pm 3.4}$ & $91.3_{\pm 0.9}$ & $20.2_{\pm 1.4}$ & $82.4_{\pm 1.0}$ & 11.90 \\
ED-HNN & $42.5_{\pm 4.6}$ & $32.3_{\pm 3.5}$ & $44.6_{\pm 14.3}$ & $45.6_{\pm 3.1}$ & $62.2_{\pm 2.2}$ & $42.7_{\pm 4.2}$ & $57.9_{\pm 6.2}$ & $85.6_{\pm 2.7}$ & $19.9_{\pm 0.7}$ & $70.6_{\pm 2.9}$ & 13.05 \\
PhenomNN & $48.8_{\pm 3.5}$ & $34.4_{\pm 7.7}$ & $57.6_{\pm 4.0}$ & $53.0_{\pm 5.5}$ & $77.7_{\pm 2.4}$ & $46.4_{\pm 6.7}$ & $60.1_{\pm 5.2}$ & $96.5_{\pm 0.4}$ & $20.2_{\pm 1.4}$ & $84.6_{\pm 0.7}$ & 5.60 \\
\midrule
SheafHyperGNN & $47.4_{\pm 1.5}$ & $33.3_{\pm 4.4}$ & $52.2_{\pm 0.7}$ & $46.8_{\pm 4.8}$ & $60.3_{\pm 4.7}$ & $44.9_{\pm 5.2}$ & $54.9_{\pm 5.7}$ & $93.4_{\pm 1.5}$ & $20.5_{\pm 1.8}$ & $79.6_{\pm 0.5}$ & 10.10 \\
HJRL & $44.1_{\pm 6.4}$ & $33.4_{\pm 6.1}$ & $52.2_{\pm 6.4}$ & $50.8_{\pm 7.6}$ & - & $40.1_{\pm 2.6}$ & $61.6_{\pm 4.8}$ & $94.3_{\pm 0.8}$ & $20.7_{\pm 2.9}$ & $80.8_{\pm 0.7}$ & 8.56 \\
DPHGNN & $45.4_{\pm 6.7}$ & $35.3_{\pm 7.1}$ & $51.4_{\pm 2.9}$ & $46.5_{\pm 7.7}$ & - & $38.4_{\pm 13.1}$ & $50.1_{\pm 6.1}$ & $90.4_{\pm 0.2}$ & $19.0_{\pm 4.0}$ & $77.3_{\pm 1.8}$ & 12.67 \\
HyperGT & $29.0_{\pm 4.7}$ & $26.1_{\pm 5.8}$ & $54.8_{\pm 2.3}$ & $31.4_{\pm 7.7}$ & $41.7_{\pm 3.5}$ & $26.6_{\pm 6.6}$ & $32.6_{\pm 6.0}$ & $88.0_{\pm 1.8}$ & $20.4_{\pm 0.8}$ & $74.4_{\pm 1.8}$ & 15.80 \\
TF-HNN & $45.1_{\pm 3.9}$ & $34.7_{\pm 5.8}$ & $56.2_{\pm 5.2}$ & $50.6_{\pm 5.3}$ & $67.8_{\pm 3.2}$ & $40.0_{\pm 4.5}$ & $59.0_{\pm 1.9}$ & $96.0_{\pm 0.7}$ & $20.8_{\pm 0.7}$ & $85.3_{\pm 1.1}$ & 7.00 \\
\midrule
ZEN & \underline{$52.0_{\pm 0.3}$} & \underline{$45.4_{\pm 3.3}$} & $60.1_{\pm 3.8}$ & \underline{$58.3_{\pm 5.2}$} & $77.5_{\pm 1.5}$ & $49.9_{\pm 4.7}$ & \underline{$65.6_{\pm 4.5}$} & {\boldmath$97.6_{\pm 0.2}$} & $22.3_{\pm 0.9}$ & \underline{$85.6_{\pm 0.9}$} & \underline{2.50} \\
\midrule
\textbf{VISTA} & {\boldmath$60.2_{\pm 11.2}$} & {\boldmath$50.6_{\pm 5.0}$} & {\boldmath$60.6_{\pm 5.9}$} & {\boldmath$66.5_{\pm 7.7}$} & {\boldmath$80.7_{\pm 2.4}$} & {\boldmath$63.4_{\pm 4.0}$} & {\boldmath$69.2_{\pm 6.5}$} & \underline{$97.0_{\pm 0.2}$} & $21.3_{\pm 1.4}$ & {\boldmath$86.3_{\pm 1.3}$} & \textbf{1.50} \\
\bottomrule
\end{tabular}
\caption{Five-shot test accuracy (\%), mean$_{\pm\mathrm{std}}$ over five runs. Best results are bold and second best results are underlined. Rank is a method's rank among the methods with results on each dataset, averaged over its available datasets (lower is better).}
\label{tab:main5}

\end{table*}

\noindent\textbf{Baselines.}
We compare with eighteen representative methods. Classical convolution and
vertex--hyperedge message passing baselines include \textbf{HGNN},
\textbf{HyperGCN}, \textbf{HNHN}, \textbf{HCHA}, and \textbf{UniGCNII}
\citep{feng2019hgnn,yadati2019hypergcn,dong2020hnhn,bai2021hcha,huang2021unignn}.
Set, diffusion, and equivariant models include \textbf{AllDeepSets},
\textbf{AllSetTransformer}, \textbf{HyperND}, \textbf{EHNN}, \textbf{LEGCN},
\textbf{ED-HNN}, and \textbf{PhenomNN}
\citep{chien2022allset,prokopchik2022hypernd,kim2022ehnn,yang2022legcn,wang2023edhnn,wang2023phenomnn}.
Architectures that model structure include \textbf{SheafHyperGNN}, \textbf{HJRL},
\textbf{DPHGNN}, \textbf{HyperGT}, and \textbf{TF-HNN}
\citep{duta2023sheaf,yan2024hjrl,saxena2024dphgnn,liu2024hypergt,tang2025tfhnn};
\textbf{ZEN} is a recent method designed for few-shot hypergraph node
classification \citep{bae2025zen}.

\noindent\textbf{Evaluation Protocol.}
For each seed, we sample $K\in\{3,5\}$ labeled vertices per class, use ten
validation vertices per class except three on NTU2012, and assign all remaining
vertices to the test set. All methods share the same cached transductive splits.
We report mean test accuracy and population standard deviation over five seeds,
with checkpoints selected by validation accuracy.

\noindent\textbf{Implementation Details.}
We use hidden dimension 128, LayerNorm, GELU, feature dropout of $0.1$ and model dropout of $0.4$,
and Adam \citep{Kingma2014AdamAM} with learning rate $0.005$, weight decay $0.001$, and gradient clipping
at $1.0$. Training lasts at most 300 epochs; validation is performed every ten
epochs, and early stopping is enabled after epoch 30. The corrective
path starts at epoch 20 and warms up over 40 epochs.

\subsection{Overall Performance}
\label{sec:overall-performance}

Table~\ref{tab:main5} presents the complete five-shot comparison. VISTA ranks
first overall with an average rank of 1.50 and achieves the highest mean accuracy
on eight of the ten datasets. It exceeds the strongest baseline by 12.19 points
on Cora-ML-Cite, 8.22 points on Cora, and 8.14 points on Coauthor-Cora. The
three-shot results in Appendix~C.1 cover the same ten
datasets. Under three-shot supervision, VISTA also delivers the best overall
performance, attaining the highest mean accuracy on Cora, Coauthor-Cora,
Coauthor-DBLP, DBLP-Cite, and NTU2012. Together, the two label budgets support
strong and consistent performance for few-shot hypergraph node classification.

\begin{figure}[t]
    \centering
    \includegraphics[width=\columnwidth]{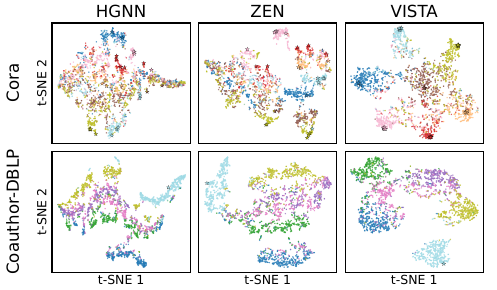}
    \caption{t-SNE visualizations under the five-shot protocol on
    Cora and Coauthor-DBLP\@. Columns compare HGNN, ZEN, and VISTA;
    colors denote true classes, and star markers denote labeled support vertices. }
    \label{fig:main-tsne}
\end{figure}

\noindent\textbf{Representation Visualization.}
We visualize the learned representations using t-SNE
\citep{vandermaaten2008tsne}. Figure~\ref{fig:main-tsne} compares HGNN, ZEN,
and VISTA on Cora and Coauthor-DBLP\@. In these 2D projections,
VISTA forms more compact regions for several classes and shows clearer local
separation in parts of both datasets. These qualitative patterns are consistent
with the accuracy gains in Table~\ref{tab:main5}.

\subsection{Ablation Study}
\label{sec:ablation}

To evaluate the contribution of each component, we compare \method{} with three
variants on seven datasets under identical splits, training budget, and
checkpoint selection: a model that keeps only the Base Propagation Path (Raw), a
model that keeps repair and fusion but replaces the learned Primal--Dual risk
with a fixed score based on feature differences (w/o IRD), and a model that keeps
the diagnosis objectives but removes the Risk-Conditioned Corrective Path and Adaptive
Base--Repair Fusion, so that the risks no longer act on propagation (w/o Repair).

\begin{table}[!ht]
\centering

\scriptsize
\renewcommand{\arraystretch}{0.94}
\setlength{\tabcolsep}{2pt}
\begin{tabular}{lcccc}
\toprule
Dataset & Raw & w/o IRD & w/o Repair & Full \\
\midrule
Cora & $43.56\!\pm\!2.33$ & $51.00\!\pm\!8.89$ & $57.68\!\pm\!7.55$ & {\boldmath$60.18\!\pm\!11.15$} \\
CiteSeer & $36.56\!\pm\!3.31$ & $30.97\!\pm\!6.26$ & $47.20\!\pm\!4.61$ & {\boldmath$50.56\!\pm\!4.96$} \\
PubMed & $56.73\!\pm\!1.85$ & $56.67\!\pm\!1.68$ & $56.05\!\pm\!1.96$ & {\boldmath$60.62\!\pm\!5.85$} \\
Coauthor-Cora & $51.91\!\pm\!2.71$ & $60.32\!\pm\!8.47$ & $62.82\!\pm\!4.19$ & {\boldmath$66.47\!\pm\!7.67$} \\
Coauthor-DBLP & $65.61\!\pm\!2.77$ & $68.72\!\pm\!6.16$ & $76.41\!\pm\!4.32$ & {\boldmath$80.67\!\pm\!2.43$} \\
Cora-ML-Cite & $44.71\!\pm\!2.08$ & $47.88\!\pm\!7.69$ & $60.20\!\pm\!3.62$ & {\boldmath$63.37\!\pm\!4.03$} \\
DBLP-Cite & $57.42\!\pm\!5.17$ & $61.96\!\pm\!8.13$ & $66.43\!\pm\!2.86$ & {\boldmath$69.23\!\pm\!6.48$} \\
\midrule
\textbf{Average} & $50.93$ & $53.93$ & $60.97$ & {\boldmath$64.44$} \\
\bottomrule
\end{tabular}
\caption{Five-shot accuracy (\%) over five runs. All variants use identical splits and training budgets. The best result in each row is bold.}
\label{tab:ablation}

\end{table}

As shown in Table~\ref{tab:ablation}, the full model (Full) achieves the best
accuracy on all seven datasets and raises the average from 50.93\% for Raw to
64.44\%, confirming the complementary roles of diagnosis and repair. Replacing
the learned diagnosis with the fixed score causes the largest drop, 10.51 points
on average and 19.59 points on CiteSeer, and leaves w/o IRD no better than Raw on
CiteSeer and PubMed, indicating that the benefit of repair depends on accurate
risks. Removing repair and fusion lowers the average by 3.47 points and degrades
every dataset, by up to 4.57 points on PubMed. Since the diagnosis
objectives alone already improve six of the seven datasets over Raw, letting the
risks regulate propagation adds to their benefit as an auxiliary
training signal.

\subsection{Identification of Harmful Incidences}
\label{sec:harm-identification}

\method{} attenuates each incidence by its diagnosed risk, so the risk should be
high where an incidence hurts prediction. We compare it with the feature
distance between a vertex and the other members of its hyperedge, the simplest
signal of an out-of-place member. Among memberships added to sampled hyperedges
of Coauthor-DBLP, the risk separates the harmful ones, which raise the local
prediction loss, from harmless ones with an area under the receiver operating
characteristic curve (AUROC) of 0.7474 against 0.6000 for the feature distance.
On the observed incidences of Cora, Coauthor-DBLP, and Cora-ML-Cite, it predicts
which incidences lower the local loss when attenuated better than both chance and
the feature distance (paired tests, Holm-corrected $p<0.05$). Appendix~C.2
reports all datasets.

\subsection{Robustness to Incidence Perturbations}
\label{sec:robustness}

After clean training, we evaluate Raw and VISTA on perturbed copies of the full
observed hypergraph. Random endpoint swapping preserves the total incidence
count, the incidence degree of every vertex, and the size of every hyperedge.
Adversarial rewiring constructs class-conflicting memberships, inconsistent with labels, through a
separate offline stress test generator, after which both models perform inference
on the resulting perturbed hypergraph. Robustness is measured as the drop from
each model's own clean accuracy.

\begin{table}[!ht]
\centering

\scriptsize
\renewcommand{\arraystretch}{0.94}
\setlength{\tabcolsep}{2.6pt}
\begin{tabular}{llccc}
\toprule
Perturbation & Ratio & Raw & VISTA & Reduction \\
\midrule
Random & $5\%$  & 0.83 & 0.38 & 0.44 \\
Random & $10\%$ & 1.56 & 0.72 & 0.84 \\
Random & $20\%$ & 3.01 & 1.37 & 1.64 \\
Random & $30\%$ & 4.42 & 1.98 & 2.44 \\
\midrule
Adversarial & $5\%$  & 1.32 & 0.67 & 0.65 \\
Adversarial & $10\%$ & 2.42 & 1.27 & 1.16 \\
Adversarial & $20\%$ & 4.63 & 2.46 & 2.17 \\
\bottomrule
\end{tabular}

\caption{Average drops in accuracy points over seven datasets under incidence rewiring at test time.
}
\label{tab:robustness-summary}
\end{table}

Table~\ref{tab:robustness-summary} shows that VISTA consistently reduces
accuracy degradation at every perturbation ratio. Under random rewiring, the
reduction grows from 0.44 points at 5\% to 2.44 points at 30\%; at the highest
ratio, Raw loses 4.42 points whereas VISTA loses only 1.98. Under
adversarial rewiring, VISTA reduces the drop by 0.65, 1.16, and 2.17
points at 5\%, 10\%, and 20\%, respectively. The widening advantage as the
perturbation level increases indicates improved stability from controlling
propagation at each incidence under the tested structural corruptions. Exact rewiring algorithms and
the 30\% random results per dataset are provided in
Appendix~C.3.

\subsection{Hyperparameter Sensitivity}
\label{sec:sensitivity}

\begin{figure}[!ht]
    \centering
    \includegraphics[width=\columnwidth]{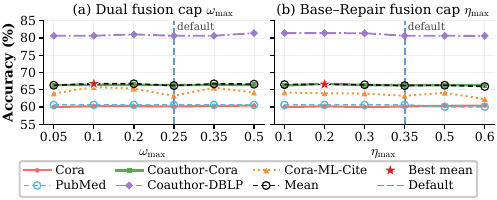}
    \caption{Five-shot sensitivity to the Dual fusion cap $\omega_{\max}$
    and Base--Repair fusion cap $\eta_{\max}$ over five seeds.
    Stars mark the highest mean across the five datasets shown.
    Vertical dashed lines mark the defaults.}
    \label{fig:sensitivitydualbase}
\end{figure}

We retrain \method{} on the five main splits, varying one fusion cap at a time.
Over $\omega_{\max}\in[0.05,0.50]$ and $\eta_{\max}\in[0.10,0.60]$, the mean
accuracy over eight datasets changes by at most 0.29 and 0.33 points
(Figure~\ref{fig:sensitivitydualbase}; Appendix~C.4), about a tenth of the 3.47
points lost without repair and fusion (Table~\ref{tab:ablation}). The gain thus
comes from the risk-conditioned correction itself, whose strength needs little
tuning: the default $(0.25,0.35)$ lies within 0.29 points of the best.
Cora-ML-Cite varies most, by 2.53 points, with no monotonic trend.

\subsection{Efficiency Analysis}
\label{sec:efficiency}

With sparse incidence operations, both the base and corrective propagation paths
scale linearly with the number of observed incidences. The diagnostic networks
operate per incidence and preserve the sparse computational structure of the
encoder.
Complete time and memory complexity expressions and reproducibility
configuration are given in Appendix~C.5.

\section{Conclusion}

In this work, we proposed \method{} for reliable few-shot hypergraph node classification. It diagnoses vertex--hyperedge incidence risk from complementary Primal and Dual contexts, and regulates bidirectional propagation through Credibility-Mass Repair and Adaptive Base--Repair Fusion without altering the observed topology. Experiments on ten benchmarks show that \method{} achieves the best overall performance under both three-shot and five-shot supervision, while suffering smaller accuracy degradation than Raw under random and adversarial incidence rewiring. These results validate reliability modeling at the incidence level for improving few-shot prediction and structural robustness while preserving informative higher-order relations.

\section*{Acknowledgments}
Our work is supported by the National Natural Science Foundation of China (No. 62372209 and No. 62372494) and the CNPC Innovation Fund (No. 2026DQ02020). Fausto Giunchiglia's work is funded by the European Union's Horizon 2020 FET Proactive Project (No. 823783).

\bibliography{Guan}

\clearpage
\appendix
\setcounter{secnumdepth}{2}
\setcounter{section}{0}
\setcounter{equation}{0}
\setcounter{table}{0}
\setcounter{figure}{0}
\makeatletter
\@addtoreset{equation}{section}
\@addtoreset{table}{section}
\@addtoreset{figure}{section}
\makeatother
\renewcommand{\thesection}{\Alph{section}}
\renewcommand{\thesubsection}{\thesection.\arabic{subsection}}
\renewcommand{\thesubsubsection}{\thesubsection.\arabic{subsubsection}}
\renewcommand{\theequation}{\thesection\arabic{equation}}
\renewcommand{\thetable}{\thesection\arabic{table}}
\renewcommand{\thefigure}{\thesection\arabic{figure}}

\section{Counterfactual Analysis of Incidence Reliability}
\label{app:cih}

\noindent\textbf{Counterfactual Incidence Harm.}
Conventional hypergraph neural networks propagate all observed incidences through aggregation from vertices to hyperedges and from hyperedges to vertices. Since different incidences may contribute differently, a locally adverse interaction can affect both its hyperedge representation and the vertices receiving messages from that hyperedge.

To examine this effect, we train the Raw variant, which uses only the Base Propagation Path, and freeze its parameters. Let $\mathcal{G}$ denote the observed hypergraph with its features. For a sampled incidence $i=(v,e)$, we construct $\mathcal{G}^{-i}$ by removing only $(v,e)$ while retaining all features and other incidences. Let $\mathcal{T}_e=\mathcal{V}(e)\cap\mathcal{V}_{\mathrm{te}}$ denote the test vertices in the original hyperedge. Their local mean negative log likelihood is
\begin{equation}
\ell_e(\mathcal{G})
=-\frac{1}{|\mathcal{T}_e|}
\sum_{u\in\mathcal{T}_e}\log\widehat{\mathbf Y}_{u,y_u}.
\end{equation}
We define the counterfactual incidence harm as
\begin{equation}
\operatorname{CIH}_i
=\ell_e(\mathcal{G})-\ell_e(\mathcal{G}^{-i}).
\end{equation}
A positive $\operatorname{CIH}_i$ means that removing $i$ lowers the local loss, so $i$ is harmful. Over the set $\mathcal S\subseteq\mathcal I$ of sampled incidences, we report the harm ratio, the mean harm, and the mean CIH:
\begin{align}
R_{\mathrm{harm}}
&=\frac{1}{|\mathcal S|}\sum_{i\in\mathcal S}
\mathbf 1[\operatorname{CIH}_i>0],\\
\operatorname{MeanHarm}
&=\frac{1}{|\mathcal S|}\sum_{i\in\mathcal S}
\max(\operatorname{CIH}_i,0),\\
\operatorname{MeanCIH}
&=\frac{1}{|\mathcal S|}\sum_{i\in\mathcal S}
\operatorname{CIH}_i.
\end{align}

\noindent\textbf{Diagnostic Protocol and Statistics per Dataset.}\label{app:risk-protocol}
We conduct the study under the five-shot protocol with five random seeds and
1,000 sampled incidences per seed, drawn uniformly from the incidences whose hyperedge has at least two members and at least one test vertex. Table~\ref{tab:e2_cih} reports the complete
statistics for each dataset.
Test labels enter only this offline diagnostic analysis.

\begin{table}[!htbp]
\centering
\scriptsize
\caption{Counterfactual incidence harm analysis under the five-shot protocol. Results are mean $\pm$ population standard deviation over five seeds.}
\label{tab:e2_cih}
\setlength{\tabcolsep}{3.2pt}
\resizebox{\columnwidth}{!}{%
\begin{tabular}{lccc}
\toprule
Dataset & Harm Ratio (\%) & Mean Harm & Mean CIH \\
\midrule
Cora            & $40.40\pm1.73$ & $0.0316\pm0.0046$ & $-0.0292\pm0.0140$ \\
CiteSeer        & $43.40\pm2.52$ & $0.0501\pm0.0101$ & $-0.0236\pm0.0176$ \\
PubMed          & $47.46\pm0.80$ & $0.0041\pm0.0025$ & $\phantom{-}0.0003\pm0.0019$ \\
Coauthor-Cora   & $38.72\pm1.22$ & $0.0320\pm0.0023$ & $-0.0312\pm0.0075$ \\
Coauthor-DBLP   & $38.42\pm1.60$ & $0.0228\pm0.0021$ & $-0.0198\pm0.0052$ \\
Cora-ML-Cite    & $43.66\pm1.27$ & $0.0161\pm0.0028$ & $-0.0118\pm0.0022$ \\
DBLP-Cite       & $44.94\pm2.53$ & $0.0103\pm0.0022$ & $-0.0080\pm0.0031$ \\
\midrule
Average         & $42.43$ & $0.0239$ & $-0.0176$ \\
\bottomrule
\end{tabular}%
}
\end{table}

Harm frequency and magnitude capture different aspects of propagation risk.
PubMed has the largest harmful incidence ratio but a small mean positive harm,
whereas CiteSeer has a lower frequency and a larger positive magnitude. Mean CIH is negative on six datasets and close to zero on PubMed. Thus, individual incidences can be locally adverse, while uniformly deleting a single incidence is not beneficial on average under this protocol with a frozen model. The study motivates regulating each incidence continuously according to its risk.

Figure~1(b) of the main paper plots the Harm Ratio column of Table~\ref{tab:e2_cih}, whose average is $42.43\%$. Figure~1(c) plots the CIH values per incidence behind Table~\ref{tab:e2_cih}, pooling the 5,000 sampled incidences of each dataset over the five seeds; values with $|\operatorname{CIH}|<10^{-6}$ (at most $0.4\%$ per dataset) are drawn in the innermost bin, and six exact zeros among the 35,000 incidences are omitted. Its diamonds mark the Mean CIH column. Harmful and beneficial effects span comparable magnitudes, so deleting a misidentified incidence can cost as much as deleting a truly harmful one gains.

\section{Method Details}

\subsection{Hyperparameter Configuration}
\label{app:reproducibility}

Table~\ref{tab:confirmed-config} lists all hyperparameter values used in the reported experiments, in the order of the Method section. One configuration is shared by all datasets. Only the hyperparameters that appear in the main paper carry a symbol; the forms below write the other values as numbers.

\begin{table}[!htbp]
\centering
\scriptsize
\caption{Model and training settings used in all reported experiments.}
\label{tab:confirmed-config}
\setlength{\tabcolsep}{2.7pt}
\begin{tabular}{lll}
\toprule
Group & Setting & Value \\
\midrule
Width & hidden / detector and scorer & 128 / 128 \\
Width & Dual weight / vertex scale / regime head & 32 / 32 / 16 \\
Encoder & feature / model dropout & 0.10 / 0.40 \\
Diagnosis & Dual fusion cap $\omega_{\max}$ & 0.25 \\
Diagnosis & Dual weight without Primal context & 0.20 \\
Diagnosis & confidence count / spread scale & 2 / 0.25 \\
Diagnosis & vertex-scale floor & 0.20 \\
Corruption & changed fraction / cap per epoch & 0.10 / 4096 \\
Repair & action cap $a_{\max}$ & 0.45 \\
Repair & $\sigma_a$ threshold / temperature & 0.08 / 0.08 \\
Repair & warmup start / length (epochs) & 20 / 40 \\
Repair & regime threshold / temperature / scale & 0.55 / 0.20 / 0.10 \\
Repair & credibility level $\rho_0$ / confidence floor & 0.55 / 0.25 \\
Mass & badness scale & 0.60 \\
Mass & Pool weights: mean / root mean square / max & 0.10 / 0.75 / 0.15 \\
Fusion & Base--Repair fusion cap $\eta_{\max}$ & 0.35 \\
Fusion & $\sigma_\eta$ threshold / temperature & 0.04 / 0.04 \\
Fusion & warmup start / length (epochs) & 20 / 30 \\
Fusion & support floors: transport / agreement & 0.35 / 0.50 \\
Transport & cosine temperature / floor & 0.25 / 0.05 \\
Transport & threshold / temperature & 0.15 / 0.10 \\
Loss & $\lambda_{\mathrm{det}}$ / $\lambda_{\mathrm{cf}}$ / $\lambda_{\mathrm{aux}}$ & 0.20 / 0.10 / 0.10 \\
Loss & label smoothing / distillation temperature & 0.05 / 2.00 \\
Loss & positive-weight cap / teacher confidence & 20 / 0.55 \\
Optimizer & learning rate / weight decay / clipping & 0.005 / 0.001 / 1.0 \\
Schedule & epochs / validation interval & 300 / 10 \\
Schedule & early stopping start / patience (epochs) & 30 / 30 \\
\bottomrule
\end{tabular}
\end{table}

\subsection{Incidence Risk Diagnosis}
\label{app:ird}

\noindent\textbf{Complete Diagnostic Contexts.}
For an incidence $(v,e)$, the availability masks are $A^P_{ve}=\mathbf 1[|\mathcal V(e)|>1]$ and $A^D_{ve}=\mathbf 1[\mathcal E^D_{ve}\neq\varnothing]$, where $\mathcal E^D_{ve}=\{e'\in\mathcal E(v)\setminus\{e\}\mid|\mathcal V(e')|>1\}$. The two contexts are
\begin{equation}
\mathbf c^P_{ve}=\frac{\sum_{u\in\mathcal V(e)}\mathbf h_u-\mathbf h_v}{|\mathcal V(e)|-1},
\qquad
\mathbf c^D_{ve}=\frac{1}{|\mathcal E^D_{ve}|}\sum_{e'\in\mathcal E^D_{ve}}\mathbf z^B_{e'}.
\label{eq:app-contexts}
\end{equation}
With $\nu_{ve}=\frac{1}{d_h|\mathcal E^D_{ve}|}\sum_{e'\in\mathcal E^D_{ve}}\|\mathbf z^B_{e'}-\mathbf c^D_{ve}\|_2^2$ the mean squared deviation per coordinate, the Dual confidence is
\begin{equation}
\gamma_{ve}=A^D_{ve}\big(1-\exp(-|\mathcal E^D_{ve}|/2)\big)\exp(-\nu_{ve}/0.25).
\label{eq:dual-confidence}
\end{equation}
Unavailable contexts are set to zero only inside the corresponding detector input, and the availability masks in Eq.~\eqref{eq:app-risk} exclude the resulting scores from the risk. These scores are still computed and enter the vertex averages below, including the disagreement $\Delta_v$ that the vertex scale and the support factor $g_v$ of the fusion gate use.

\noindent\textbf{Complete Risk.}
We write $\langle x\rangle_v$ for the average of $x_{ve}$ over $\mathcal E(v)$ and $\langle x\rangle_e$ for the average of $x_{ve}$ over $\mathcal V(e)$. Let $\operatorname{Rank}(x)$ denote the quantile rank of $x$ within the current graph, discretized into 32 bins whose edges are estimated from at most 20{,}000 values (0.5 when all values are equal); the population is the incidence list for the Dual weight head and the hyperedge set for the regime gate. The Dual weight and the vertex scale are
\begin{equation}
\begin{aligned}
\omega_{ve}={}&\omega_{\max}\gamma_{ve}\,\sigma\big(f_\omega(s^P_{ve},s^D_{ve},|s^P_{ve}-s^D_{ve}|,A^P_{ve},A^D_{ve},\\
&\operatorname{Rank}(\log(1+|\mathcal E(v)|)),\operatorname{Rank}(\log(1+|\mathcal V(e)|)))\big),\\
\kappa_v={}&0.2+0.8\,\sigma\big(f_\kappa(\mathbf h_v,\langle s^P\rangle_v,\langle s^D\rangle_v,\Delta_v,\langle\gamma\rangle_v)\big),
\end{aligned}
\label{eq:fusion-scale}
\end{equation}
where $f_\omega$ and $f_\kappa$ are MLPs applied to the concatenated inputs and $\Delta_v=\langle|s^P-s^D|\rangle_v$. The incidence risk is
\begin{equation}
\begin{aligned}
r_{ve}=\kappa_v\Big(&A^P_{ve}\big[(1-\omega_{ve})s^P_{ve}+\omega_{ve}s^D_{ve}\big]\\
&+(1-A^P_{ve})\,0.2\,\gamma_{ve}s^D_{ve}\Big),
\end{aligned}
\label{eq:app-risk}
\end{equation}
and $r_v=\langle r\rangle_v$. Eq.~(7) of the main paper is the case $A^P_{ve}=1$.

\noindent\textbf{Bounded Incidence Risk.}
The scores $s^P_{ve}$ and $s^D_{ve}$ and the confidence $\gamma_{ve}$ lie in $[0,1]$, and $\omega_{ve}\leq\omega_{\max}\leq1$. For $A^P_{ve}=1$, the bracket in Eq.~\eqref{eq:app-risk} is a convex combination of values in $[0,1]$ that equals $s^P_{ve}$ when $A^D_{ve}=0$, because then $\gamma_{ve}=\omega_{ve}=0$. For $A^P_{ve}=0$, the risk reduces to $0.2\kappa_v\gamma_{ve}s^D_{ve}\in[0,0.2]$, which is zero when $A^D_{ve}=0$. Since $\kappa_v\in[0.2,1]$,
\begin{equation}
0\leq r_{ve}\leq1,
\qquad
0\leq r_v\leq1,
\label{eq:app-risk-bound}
\end{equation}
so the clipping of $r_{ve}$ to $[0,1]$ in the implementation never acts.

\noindent\textbf{Synthetic Corruption Supervision.}
VISTA stores the observed incidences as a list $((v_i,e_i))_{i=1}^{|\mathcal I|}$, samples disjoint pairs of positions $(i,j)$, and exchanges the vertices $v_i$ and $v_j$ while retaining $e_i$ and $e_j$. A pair is rejected when either new membership is already present in the input incidence set; two accepted swaps of the same epoch can still create the same new membership. The binary target $y_i$ of position $i$ equals one when the position changed and zero otherwise. The sampler targets
\begin{equation}
n_{\mathrm{pair}}=\max\!\big(1,\lfloor\min(4096,\lceil0.1|\mathcal I|\rceil)/2\rfloor\big)
\label{eq:realized-corruption}
\end{equation}
disjoint pairs and fills them greedily from $16n_{\mathrm{pair}}$ random candidate pairs, so at most $2n_{\mathrm{pair}}$ positions change, and fewer when valid candidates are scarce.
The positive weight of the detection loss in Appendix~\ref{app:training} balances changed and unchanged incidences.

\subsection{Credibility-Mass Repair}
\label{app:cmr}

\noindent\textbf{Complete Repair Action.}
Let $f_{\mathrm{E2V}}$ denote the learned E2V scorer of the base path. The member dispersion of a hyperedge and its regime input are
\begin{equation}
\begin{aligned}
\delta_e&=\big\langle1-\cos(\mathbf h_v,\mathbf z_e^B)\big\rangle_e,\\
\mathbf t_e&=\big[\delta_e,\langle r\rangle_e,\operatorname{Rank}(\log(1+|\mathcal V(e)|)),\\
&\qquad\log(1+|\mathcal V(e)|)/\max_{e'}\log(1+|\mathcal V(e')|)\big].
\end{aligned}
\label{eq:regime-feature}
\end{equation}
With the epoch $t$ and the learned regime head $f_q$,
\begin{equation}
\begin{aligned}
w^R_t&=
\begin{cases}
0, & t<20,\\
\min\!\left(1,\dfrac{t-19}{40}\right), & t\geq20,
\end{cases}\\
q_e&=\operatorname{clip}\!\left(
\sigma\!\left(\frac{0.55-\delta_e}{0.2}\right)
+0.1\tanh(f_q(\mathbf t_e)),0,1\right),\\
a_{ve}&=a_{\max}\,w^R_t\,q_e\,\sigma_a(r_{ve}),
\qquad
\sigma_a(x)=\sigma\!\left(\frac{x-0.08}{0.08}\right),
\end{aligned}
\label{eq:repair-regime-detail}
\end{equation}
where $\operatorname{clip}(x,l,h)=\min\{h,\max\{l,x\}\}$. Eq.~(8) of the main paper is the case $w^R_t=1$.

\noindent\textbf{Bounds of Repair Controls.}
For $0\leq a_{\max}\leq1$, Eq.~\eqref{eq:repair-regime-detail} yields $0\leq a_{ve}\leq a_{\max}$. Because $\widetilde\gamma_{ve}=0.25+0.75\gamma_{ve}\in[0.25,1]$, the credibility in Eq.~(9) satisfies
\begin{equation}
1-a_{\max}(1-\rho_0)\leq\rho_{ve}\leq1,
\label{eq:app-raw-credibility-bound}
\end{equation}
so $\rho_{ve}\geq0.7975$ under the reported values. The implementation computes the badness as $b_{ve}=\max(1-\rho_{ve},0.6a_{ve}\widetilde\gamma_{ve})$; since $1-\rho_{ve}=(1-\rho_0)a_{ve}\widetilde\gamma_{ve}$ and $1-\rho_0=0.45<0.6$, this equals $0.6a_{ve}\widetilde\gamma_{ve}\leq0.27$. The pooled badness is
\begin{equation}
\operatorname{Pool}_{v\in\mathcal V(e)}b_{ve}
=0.10\langle b\rangle_e+0.75\langle b^2\rangle_e^{1/2}+0.15\max_{v\in\mathcal V(e)}b_{ve},
\label{eq:app-pool}
\end{equation}
a convex combination of values at most 0.27, so $\mu_e\geq0.73$. The implementation also clips $\rho_{ve}$ to $[0.30,1]$ and $\mu_e$ to $[0.45,1]$, and raises $\rho_{ve}$ at a vertex whenever $\sum_{e\in\mathcal E(v)}\rho_{ve}<0.35|\mathcal E(v)|$; these bounds rule out all three, so they never change the reported results. The implementation first forms $1-a_{ve}(1-\rho_0)$ and recovers the action for the badness term from it, which gives $a_{ve}$ exactly for $\rho_0<1$; Eq.~(9) writes the composed form.

\noindent\textbf{Exact Repaired Directional Normalization.}
Credibility modulates the V2E coefficients before renormalization:
\begin{equation}
\alpha^R_{ve}=\frac{\alpha^B_{ve}\rho_{ve}}
{\sum_{u\in\mathcal V(e)}\alpha^B_{ue}\rho_{ue}},
\qquad
\mathbf z_e^R=\sum_{v\in\mathcal V(e)}\alpha^R_{ve}\mathbf h_v.
\label{eq:repaired-v2e}
\end{equation}
The shared E2V scorer is evaluated again on the repaired hyperedge states, after which
\begin{equation}
\beta^R_{ve}=\frac{\rho_{ve}\exp f_{\mathrm{E2V}}(\mathbf h_v,\mathbf z_e^R)}
{\sum_{e'\in\mathcal E(v)}\rho_{ve'}\exp f_{\mathrm{E2V}}(\mathbf h_v,\mathbf z_{e'}^R)}.
\label{eq:repaired-e2v-detail}
\end{equation}
These coefficients are used in Eqs.~(11) and~(12).

\noindent\textbf{Normalization of Repaired Propagation.}
Ignoring only the numerical stabilizer used in implementation, Eqs.~\eqref{eq:repaired-v2e} and~\eqref{eq:repaired-e2v-detail} satisfy
\begin{equation}
\sum_{v\in\mathcal V(e)}\alpha^R_{ve}=1,
\qquad
\sum_{e\in\mathcal E(v)}\beta^R_{ve}=1.
\label{eq:app-repair-normalization}
\end{equation}
For example,
\begin{equation}
\sum_{v\in\mathcal V(e)}\alpha^R_{ve}
=\frac{\sum_{v\in\mathcal V(e)}\alpha^B_{ve}\rho_{ve}}
{\sum_{u\in\mathcal V(e)}\alpha^B_{ue}\rho_{ue}}=1.
\label{eq:app-v2e-normalization}
\end{equation}
The E2V identity follows analogously after credibility modulation. Both identities hold for every hyperedge in $\mathcal I$, which has at least one member, and every vertex with $\mathcal E(v)\neq\varnothing$; the denominators are positive because softmax weights are positive and $\rho_{ve}\geq0.7975$. An isolated vertex has an empty E2V sum and receives the zero message, and vertex averages over its empty $\mathcal E(v)$ are set to zero (the implementation clamps degree denominators at one and weight normalizers at $10^{-12}$).

\noindent\textbf{Preservation of Incidence Support.}
Every coefficient in Eqs.~(3), (4), (11), and~(12) is indexed by an observed incidence $(v,e)\in\mathcal I$; extending $\alpha^R_{ve}$ and $\mu_e\beta^R_{ve}$ by zero outside $\mathcal I$ leaves every other pair with a zero coefficient. Therefore no message is evaluated for $(v,e)\notin\mathcal I$, and the corrective path changes weights on the observed support without introducing or deleting incidence indices.

\subsection{Adaptive Base--Repair Fusion}
\label{app:fusion}

\noindent\textbf{Complete Fusion Gate.}
The transport weight of an incidence and the transport confidence are
\begin{equation}
\begin{aligned}
\zeta_{ve}&=\operatorname{stopgrad}(\beta^R_{ve})(1-\langle r\rangle_e)
\sigma\!\left(\frac{\cos(\mathbf h_v,\mathbf z_e^R)}{0.25}\right),\\
c^{\mathrm{trans}}_{ve}&=\mathbf 1[x>0]\left(0.05+0.95\,
\sigma\!\left(\frac{x-0.15}{0.1}\right)\right),\\
x&=\sum_{e'\in\mathcal E(v)\setminus\{e\}}\zeta_{ve'},
\end{aligned}
\label{eq:transport-confidence}
\end{equation}
where $\operatorname{stopgrad}$ blocks gradients and $x$ is the support $v$ retains from its other hyperedges; the implementation subtracts $\zeta_{ve}$ from the sum over $\mathcal E(v)$, clips the result at zero, and treats support at or below $10^{-12}$ as zero. With $c^{\mathrm{trans}}_v=\langle c^{\mathrm{trans}}\rangle_v$, the support factor and the fusion gate are
\begin{equation}
\begin{aligned}
g_v&=(0.35+0.65c^{\mathrm{trans}}_v)\big(0.5+0.5(1-\Delta_v)\big),\\
\eta_v&=\eta_{\max}\,w^F_t\,\sigma_\eta(r_v)\,g_v,
\qquad
\sigma_\eta(x)=\sigma\!\left(\frac{x-0.04}{0.04}\right),\\
w^F_t&=
\begin{cases}
0, & t<20,\\
\min\!\left(1,\dfrac{t-19}{30}\right), & t\geq20.
\end{cases}
\end{aligned}
\label{eq:fusion-warmup-detail}
\end{equation}
Eq.~(13) of the main paper is the case $w^F_t=1$.

\noindent\textbf{Convex Local and Global Interpolation.}
Since $a_{ve}\in[0,a_{\max}]$ with $a_{\max}\leq1$, the message $\mathbf m^R_{ve}$ in Eq.~(12) is a convex local interpolation. Likewise, $0\leq\eta_v\leq\eta_{\max}\leq1$ in Eq.~(13), so
\begin{equation}
\|\mathbf h_v^F\|_2\leq(1-\eta_v)\|\mathbf h_v^B\|_2
+\eta_v\|\mathbf h_v^R\|_2.
\label{eq:app-final-convex}
\end{equation}

\subsection{Model Optimization and Training}
\label{app:training}

\noindent\textbf{Complete Optimization Losses.}
On the corrupted list, two positions can hold the same membership after swapping (Appendix~\ref{app:ird}), so contexts, availability masks, and the detection loss count repeated memberships separately. At position $i$, the Primal context uses all other positions in the same hyperedge, and the Dual context uses all other positions of the same vertex whose hyperedges have at least two entries. For each view $k\in\{P,D\}$, let $\mathcal I_k$ be the set of positions whose context in view $k$ is available, and let $s^k_i$ be the score of view $k$ at position $i$. Then
\begin{equation}
\mathcal L_{\mathrm{det}}=\operatorname{mean}_{k}\frac{1}{|\mathcal I_k|}
\sum_{i\in\mathcal I_k}\mathrm{WBCE}_k\big(s^k_i,y_i\big),
\label{eq:det-loss}
\end{equation}
where $\mathrm{WBCE}_k$ is the binary cross entropy, computed from the detector logit, whose positive class is weighted by the number of negative targets in $\mathcal I_k$ divided by the maximum of one and the number of positive targets, clipped to $[1,20]$. The mean runs over the views with nonempty $\mathcal I_k$, and $\mathcal L_{\mathrm{det}}=0$ when both are empty. The primary loss $\mathcal L_{\mathrm{cls}}$ uses label smoothing \citep{szegedy2016rethinking} with coefficient $0.05$, while $\mathcal L_{\mathrm{aux}}$ sums the ordinary cross entropies of the base and repaired logits; the implementation weights the two terms separately, by 0.10 each.

Let $\mathbf o^B_v$ and $\mathbf o^{\mathrm{cor}}_v$ be the logits of the shared classifier from the clean base path and from the corrective path on the corrupted graph. The corrupted branch reapplies the encoder, with a fresh dropout mask, to the same input after feature dropout, and one dropout mask on the classifier input is shared by the base, repaired, fused, and corrupted logits; the teacher logits are therefore logits in training mode. The teacher set $\mathcal V_{\mathrm{conf}}$ holds all vertices whose maximum class probability under $\mathrm{softmax}(\mathbf o^B_v)$, at temperature one, is at least $0.55$; when no vertex reaches the threshold, $\mathcal V_{\mathrm{conf}}=\mathcal V$. With KL the Kullback--Leibler divergence and the distillation temperature 2,
\begin{equation}
\begin{aligned}
\boldsymbol\pi^B_v&=\mathrm{softmax}\big(
\operatorname{stopgrad}(\mathbf o^B_v)/2\big),\\
\boldsymbol\pi^{\mathrm{cor}}_v&=\mathrm{softmax}\big(
\mathbf o^{\mathrm{cor}}_v/2\big),\\
\mathcal L_{\mathrm{cf}}&=\frac{2^2}{|\mathcal V_{\mathrm{conf}}|}\sum_{v\in\mathcal V_{\mathrm{conf}}}
\mathrm{KL}\big(\boldsymbol\pi^B_v\,\Vert\,\boldsymbol\pi^{\mathrm{cor}}_v\big).
\end{aligned}
\label{eq:cf-loss}
\end{equation}

\noindent\textbf{Training and Inference.}
The synthetic incidence corruption branch is used only during training. Validation and testing evaluate the base, diagnosis, repair, fusion, and classifier paths on the observed incidence set. The warmups are indexed by the epoch $t$, starting from zero. The implementation restores the parameters selected on validation for testing but keeps $w^R_t$ and $w^F_t$ at their values from the last training epoch. During training, the repair evaluation recomputes $\alpha^B_{ve}$, $\mathbf z_e^B$, and $\mathbf m^B_{ve}$ under its own dropout masks, so these quantities coincide with those of the base path only at evaluation. The Primal and Dual output biases are initialized to $-2$, the last layer of the Dual weight head to weights scaled by $0.05$ and bias $-4$, and the last layer of the vertex scale head to zero, so training starts from $s^P_{ve},s^D_{ve}\approx0.12$, $\omega_{ve}\approx0.0045\gamma_{ve}$, and $\kappa_v=0.6$. Because each risk sigmoid has its threshold equal to its temperature, both equal $\sigma(-1)\approx0.27$ at zero risk; after the warmups, $a_{ve}\geq0.12q_e$ and $\eta_v\geq0.016$ hold for every incidence and vertex.

\noindent\textbf{Training Algorithm.}
Algorithm~\ref{alg:vista-training} summarizes the training procedure.

\begin{algorithm}[!htbp]
\caption{Training procedure for \method{}}
\label{alg:vista-training}
\begin{algorithmic}[1]
\REQUIRE Vertices $\mathcal V$, observed incidences $\mathcal I$, features $\mathbf X$, training vertices $\mathcal V_{\mathrm{tr}}$
\FOR{$t=0$ to $299$}
    \STATE Compute base representations $\mathbf h_v^B$, incidence risks $r_{ve}$, repair controls $a_{ve},\rho_{ve},\mu_e$, repaired representations $\mathbf h_v^R$, and fused representations $\mathbf h_v^F$
    \STATE Corrupt a capped subset of incidences by valid endpoint swaps and mark changed positions as detector positives
    \STATE Evaluate $\mathcal L_{\mathrm{cls}}$, $\mathcal L_{\mathrm{det}}$, $\mathcal L_{\mathrm{cf}}$, and $\mathcal L_{\mathrm{aux}}$
    \STATE Update all trainable parameters using the objective $\mathcal L$ in Eq.~(14)
    \STATE Every ten epochs, evaluate validation accuracy and keep the parameters with the best value; from epoch 30, stop once 30 epochs pass without improvement
\ENDFOR
\STATE \textbf{Inference:} restore the kept parameters, disable corruption, and evaluate only the forward path on the observed graph
\end{algorithmic}
\end{algorithm}

\section{Experimental Details and Additional Results}
\label{app:exp-details}

\noindent\textbf{Datasets.}
The ten evaluated datasets are organized following DHG-Bench where
applicable \citep{li2026dhgbench}. \textbf{Cora}, \textbf{CiteSeer}, and
\textbf{PubMed} use document features and higher-order relations
derived from citations. \textbf{Cora-ML-Cite} and \textbf{DBLP-Cite} are citation or
cocitation hypergraphs with different graph scales and incidence densities.
\textbf{Coauthor-Cora} and \textbf{Coauthor-DBLP} use higher-order
collaboration groups as hyperedges. \textbf{Amazon} is a hypergraph built from a
product network, while \textbf{ModelNet40} \citep{wu2015shapenets} and
\textbf{NTU2012} \citep{feng2019hgnn} are 3D object benchmarks represented
as hypergraphs. Table~1 reports the statistics computed from the benchmark
files.

\noindent\textbf{Baselines.}
\textbf{HGNN} applies spectral hypergraph convolution. \textbf{HyperGCN} approximates hypergraph propagation through graph reductions. \textbf{HNHN} assigns separate normalization to vertices and hyperedges. \textbf{HCHA} introduces attention over hypergraph messages, and \textbf{UniGCNII} adapts deep residual propagation to hypergraphs. \textbf{AllDeepSets} and \textbf{AllSetTransformer} formulate hypergraph propagation as set transformations invariant to permutations. \textbf{HyperND} uses nonlinear diffusion, while \textbf{EHNN} models equivariant hypergraph operators. \textbf{LEGCN} performs learning on line expansion structures, \textbf{ED-HNN} uses equivariant diffusion, and \textbf{PhenomNN} develops phenomenological hypergraph propagation. \textbf{SheafHyperGNN} introduces message transport over sheaves. \textbf{HJRL} learns joint representations from hypergraph expansions, \textbf{DPHGNN} uses dual structural perspectives, \textbf{HyperGT} employs a transformer to encode hypergraphs, and \textbf{TF-HNN} uses filtering guided by topology. \textbf{ZEN} is included as a recent method explicitly developed for learning with limited labeled vertices. A dash in the result tables marks an unavailable result. On ModelNet40 and NTU2012, the recorded EHNN runs stay at the chance level, for example 3.05\% five-shot accuracy on the 40 classes of ModelNet40, so Table~2 of the main paper and Table~\ref{tab:full3} mark these entries as unavailable.

\noindent\textbf{Evaluation Protocol.}
For all datasets, each split contains exactly $K\in\{3,5\}$ labeled vertices per class. Validation uses ten vertices per class except on NTU2012, where three are used. All remaining vertices form the test set. The observed hypergraph and complete feature matrix are visible during transductive training, but validation and test labels are not used to optimize the model. Checkpoints are selected by validation accuracy, and all methods use the same split for each seed. The implementation settings of the main paper and the values in Table~\ref{tab:confirmed-config} are used for every dataset.

\subsection{Overall Performance}
\label{app:three-shot}

\noindent\textbf{Complete Three-Shot Results.}
The three-shot setting uses the same evaluation protocol as the five-shot
comparison but reduces the support set to three labeled vertices per class.
Table~\ref{tab:full3} contains all available baseline results on the ten
evaluated datasets. VISTA obtains the highest mean accuracy on Cora,
Coauthor-Cora, Coauthor-DBLP, DBLP-Cite, and NTU2012, and the best average
rank of 2.45 among all methods. ZEN is higher on CiteSeer, PubMed, and
ModelNet40, UniGCNII is higher on Cora-ML-Cite, and HyperND is higher on
Amazon. The larger standard deviations on several relational datasets indicate
stronger dependence on the sampled support set than in the five-shot setting.

\begin{table*}[t]
\centering
\scriptsize
\caption{Complete three-shot test accuracy (\%) on ten datasets. The first nine datasets use ten validation vertices per class, while NTU2012 uses three. The best result in each column is bold, the second best result is underlined, and a dash marks an unavailable result.}
\label{tab:full3}
\resizebox{\textwidth}{!}{%
\begin{tabular}{lccccccccccc}
\toprule
Method & Cora & CiteSeer & PubMed & Coauthor-Cora & Coauthor-DBLP & Cora-ML-Cite & DBLP-Cite & ModelNet40 & Amazon & NTU2012 \\
\midrule
HGNN & $37.46\!\pm\!4.45$ & $25.86\!\pm\!3.99$ & $47.54\!\pm\!4.72$ & $34.33\!\pm\!5.15$ & $66.01\!\pm\!10.06$ & $39.80\!\pm\!10.99$ & $56.57\!\pm\!10.26$ & $93.00\!\pm\!0.53$ & $19.44\!\pm\!1.33$ & $80.76\!\pm\!0.78$ \\
HyperGCN & $35.25\!\pm\!5.73$ & $26.77\!\pm\!5.19$ & $40.75\!\pm\!10.82$ & $35.46\!\pm\!5.95$ & $49.48\!\pm\!9.23$ & $32.61\!\pm\!2.47$ & $41.55\!\pm\!7.53$ & $64.95\!\pm\!9.80$ & $18.30\!\pm\!1.70$ & $55.23\!\pm\!4.10$ \\
HNHN & $35.69\!\pm\!4.11$ & $29.33\!\pm\!6.50$ & $51.48\!\pm\!1.76$ & $29.94\!\pm\!2.09$ & $46.89\!\pm\!6.96$ & $29.84\!\pm\!3.76$ & $29.61\!\pm\!9.65$ & $82.77\!\pm\!3.09$ & $20.45\!\pm\!1.18$ & $66.58\!\pm\!2.26$ \\
HCHA & $35.42\!\pm\!3.68$ & $25.57\!\pm\!3.17$ & $47.78\!\pm\!4.41$ & $33.33\!\pm\!5.39$ & $63.84\!\pm\!10.36$ & $41.18\!\pm\!8.92$ & $55.46\!\pm\!8.28$ & $93.91\!\pm\!0.45$ & $19.76\!\pm\!1.08$ & $80.77\!\pm\!0.45$ \\
UniGCNII & $43.39\!\pm\!3.92$ & \underline{$36.43\!\pm\!3.76$} & \underline{$52.00\!\pm\!1.52$} & $48.12\!\pm\!8.02$ & $62.16\!\pm\!7.26$ & {\boldmath$45.50\!\pm\!6.03$} & $55.49\!\pm\!6.36$ & $95.43\!\pm\!0.80$ & $20.57\!\pm\!2.19$ & $78.89\!\pm\!1.22$ \\
\midrule
AllSetTransformer & $41.53\!\pm\!4.35$ & $31.76\!\pm\!5.43$ & $48.77\!\pm\!3.57$ & $44.58\!\pm\!4.69$ & $60.09\!\pm\!5.10$ & $29.12\!\pm\!5.00$ & $54.43\!\pm\!13.70$ & $93.47\!\pm\!1.01$ & $20.52\!\pm\!1.96$ & $76.61\!\pm\!2.13$ \\
AllDeepSets & $27.29\!\pm\!10.54$ & $23.25\!\pm\!2.87$ & $50.89\!\pm\!2.36$ & $40.05\!\pm\!8.72$ & $59.76\!\pm\!4.66$ & $31.35\!\pm\!5.95$ & $53.10\!\pm\!5.36$ & $91.96\!\pm\!0.79$ & $22.37\!\pm\!3.15$ & $71.58\!\pm\!3.58$ \\
HyperND & $34.53\!\pm\!6.11$ & $29.78\!\pm\!4.31$ & $48.13\!\pm\!1.80$ & $35.58\!\pm\!5.03$ & $51.83\!\pm\!6.26$ & $35.77\!\pm\!3.08$ & $42.54\!\pm\!3.36$ & $84.02\!\pm\!2.43$ & {\boldmath$25.51\!\pm\!1.33$} & $74.82\!\pm\!0.60$ \\
EHNN & $25.43\!\pm\!11.04$ & $18.80\!\pm\!4.26$ & $32.84\!\pm\!9.94$ & $17.85\!\pm\!7.64$ & $39.90\!\pm\!12.08$ & $19.72\!\pm\!3.74$ & $41.11\!\pm\!12.61$ & - & \underline{$23.28\!\pm\!1.99$} & - \\
LEGCN & $36.36\!\pm\!5.70$ & $30.05\!\pm\!3.48$ & $50.80\!\pm\!3.27$ & $36.29\!\pm\!6.36$ & $45.17\!\pm\!4.34$ & $34.39\!\pm\!2.44$ & $35.76\!\pm\!6.04$ & $89.85\!\pm\!0.99$ & $19.59\!\pm\!1.59$ & $78.15\!\pm\!0.78$ \\
ED-HNN & $33.85\!\pm\!5.85$ & $28.84\!\pm\!5.21$ & $47.99\!\pm\!4.35$ & $44.63\!\pm\!6.67$ & $56.23\!\pm\!11.31$ & $33.05\!\pm\!5.25$ & $44.71\!\pm\!6.59$ & $81.17\!\pm\!1.28$ & $22.80\!\pm\!2.30$ & $52.43\!\pm\!25.82$ \\
PhenomNN & $39.37\!\pm\!6.50$ & $29.89\!\pm\!8.37$ & $48.49\!\pm\!4.29$ & $43.74\!\pm\!6.87$ & $65.76\!\pm\!7.69$ & $38.45\!\pm\!4.44$ & $58.75\!\pm\!8.34$ & \underline{$96.06\!\pm\!0.78$} & $19.36\!\pm\!0.89$ & \underline{$82.01\!\pm\!1.11$} \\
\midrule
SheafHyperGNN & $38.78\!\pm\!4.86$ & $26.23\!\pm\!4.07$ & $45.83\!\pm\!3.61$ & $39.47\!\pm\!5.63$ & $53.88\!\pm\!8.93$ & $36.19\!\pm\!0.73$ & $48.39\!\pm\!7.88$ & $92.46\!\pm\!1.50$ & $19.69\!\pm\!0.93$ & $76.37\!\pm\!0.66$ \\
HJRL & $36.81\!\pm\!5.09$ & $23.04\!\pm\!5.75$ & - & $37.13\!\pm\!8.10$ & - & $36.36\!\pm\!2.45$ & $55.48\!\pm\!11.00$ & $94.27\!\pm\!0.64$ & $18.79\!\pm\!2.67$ & $79.28\!\pm\!0.65$ \\
DPHGNN & $37.83\!\pm\!4.27$ & $24.59\!\pm\!2.95$ & - & $38.52\!\pm\!4.77$ & - & $37.73\!\pm\!9.36$ & $42.67\!\pm\!15.18$ & $88.17\!\pm\!2.02$ & $18.07\!\pm\!4.22$ & $69.69\!\pm\!1.57$ \\
HyperGT & $24.94\!\pm\!5.90$ & $22.55\!\pm\!3.10$ & $48.46\!\pm\!1.06$ & $24.63\!\pm\!9.89$ & $31.53\!\pm\!6.92$ & $23.16\!\pm\!6.21$ & $28.54\!\pm\!7.47$ & $83.00\!\pm\!2.97$ & $19.43\!\pm\!1.04$ & $69.13\!\pm\!1.74$ \\
TF-HNN & $37.11\!\pm\!3.09$ & $27.07\!\pm\!5.79$ & $48.50\!\pm\!5.69$ & $41.67\!\pm\!7.33$ & $58.59\!\pm\!4.38$ & $26.32\!\pm\!3.43$ & $54.49\!\pm\!5.89$ & $94.91\!\pm\!0.69$ & $20.09\!\pm\!0.83$ & $81.66\!\pm\!1.34$ \\
\midrule
ZEN & \underline{$46.30\!\pm\!6.45$} & {\boldmath$37.97\!\pm\!5.38$} & {\boldmath$54.48\!\pm\!2.41$} & \underline{$50.25\!\pm\!6.77$} & \underline{$69.33\!\pm\!2.80$} & $38.35\!\pm\!4.63$ & \underline{$63.49\!\pm\!6.37$} & {\boldmath$97.30\!\pm\!0.33$} & $21.69\!\pm\!1.61$ & $81.33\!\pm\!0.41$ \\
\midrule
\textbf{VISTA} & {\boldmath$48.61\!\pm\!14.59$} & $31.94\!\pm\!9.27$ & $50.61\!\pm\!1.69$ & {\boldmath$51.74\!\pm\!11.61$} & {\boldmath$71.05\!\pm\!13.45$} & \underline{$45.29\!\pm\!8.31$} & {\boldmath$70.01\!\pm\!6.74$} & $95.83\!\pm\!0.38$ & $21.69\!\pm\!1.19$ & {\boldmath$82.81\!\pm\!1.02$} \\
\bottomrule
\end{tabular}}
\end{table*}

\noindent\textbf{Additional Representation Visualizations.}
This paragraph extends the representation visualization in
Figure~3 to six additional datasets. The figures compare
HGNN, ZEN, and VISTA under the same five-shot evaluation protocol. Colors
indicate true classes. We inspect two qualitative properties: whether
samples from the same class form localized regions, and whether regions from
different classes remain visibly mixed.

\begin{figure}[t]
    \centering
    \includegraphics[width=0.98\columnwidth]{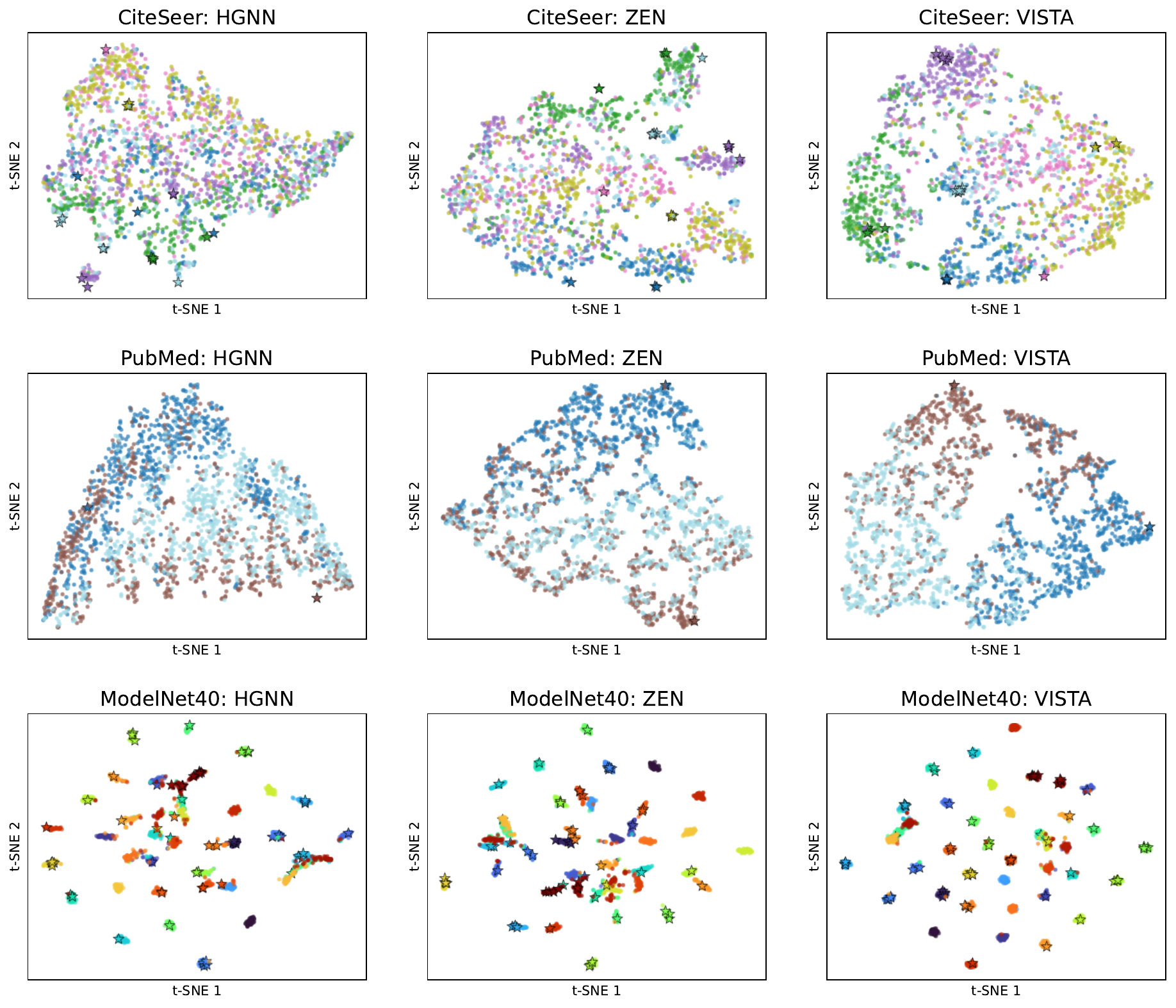}
    \caption{Additional t-SNE visualizations on CiteSeer, PubMed, and ModelNet40.
    Each row corresponds to one dataset, and columns compare HGNN, ZEN, and
    VISTA. }
    \label{fig:appendix-tsne-citation}
\end{figure}

\begin{figure}[t]
    \centering
    \includegraphics[width=0.98\columnwidth]{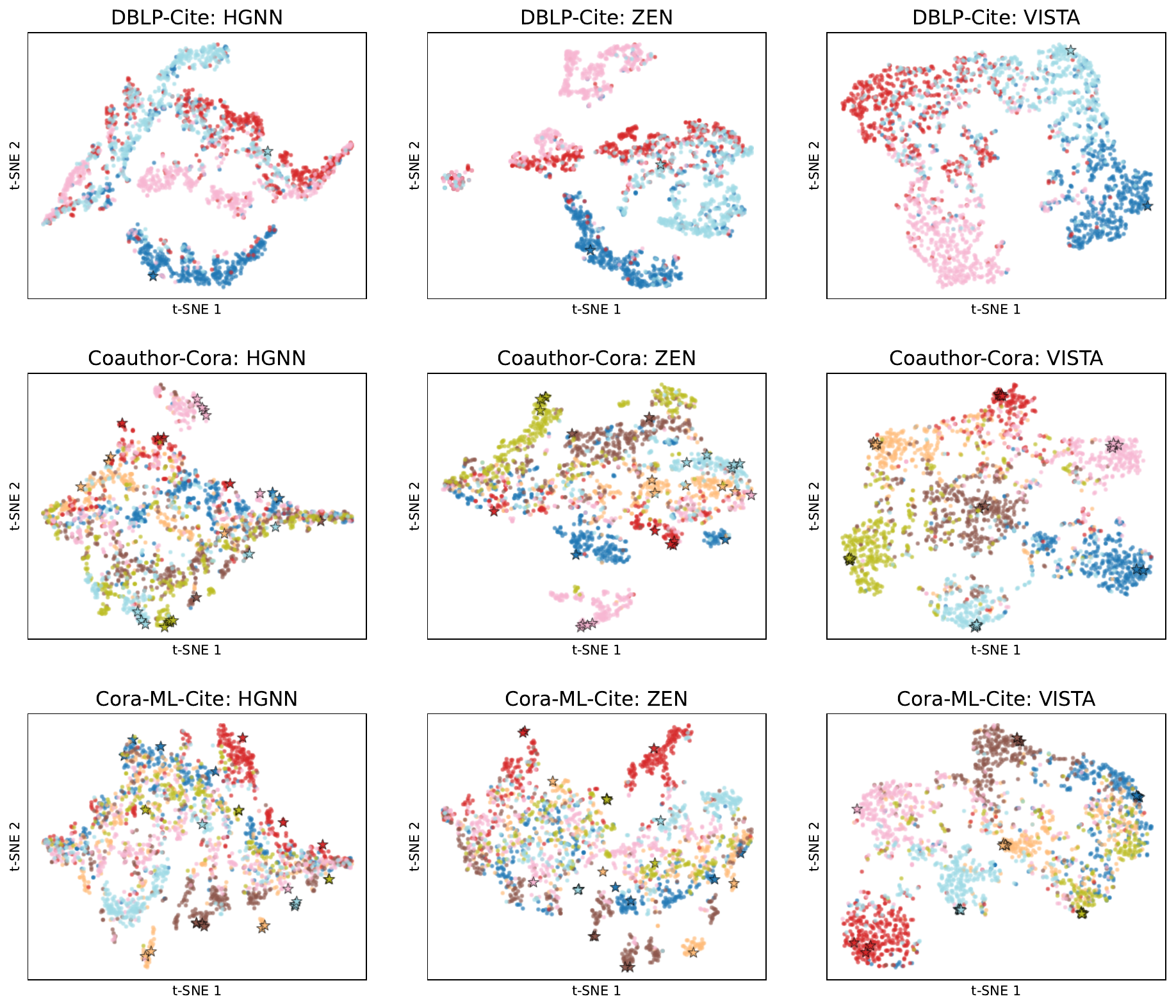}
    \caption{Additional t-SNE visualizations on DBLP-Cite, Coauthor-Cora, and Cora-ML-Cite.
    Each row corresponds to one dataset, and columns compare HGNN, ZEN, and
    VISTA. }
    \label{fig:appendix-tsne-relational}
\end{figure}

Across Figures~\ref{fig:appendix-tsne-citation}
and~\ref{fig:appendix-tsne-relational}, the effect varies with the dataset.
On CiteSeer, all three methods retain broad overlap, and VISTA forms several
localized regions near the boundary of the projection. On PubMed, VISTA
organizes the vertices into three coarse regions joined by mixed transition
areas. On Coauthor-Cora, several class groups are more localized under VISTA,
and on DBLP-Cite the classes remain partially overlapping for all three
methods. These observations are consistent with how performance varies across
datasets in the main results.

\subsection{Ablation Study and Identification of Harmful Incidences}
\label{app:harm-identification}

\noindent\textbf{Ablation Variants.}
\textbf{Raw} uses only the Base Propagation Path and the primary classification objective. \textbf{w/o IRD} replaces the learned Primal--Dual diagnosis with the fixed feature difference score $r_{ve}=\tfrac12\big(1-\cos(\mathbf h_v,\mathbf c^P_{ve})\big)$, where the Primal context $\mathbf c^P_{ve}$ is the mean of $\mathbf h_u$ over the other members $u$ of $e$, and sets $r_{ve}=0$ when $e$ has a single member. It keeps the corrective path, the fusion, and $\mathcal L_{\mathrm{cf}}$, and drops $\mathcal L_{\mathrm{det}}$, since the fixed score has no parameters to supervise. \textbf{w/o Repair} retains the learned diagnosis and $\mathcal L_{\mathrm{det}}$ but disables the Risk-Conditioned Corrective Path, Adaptive Base--Repair Fusion, and $\mathcal L_{\mathrm{cf}}$. \textbf{Full} uses the complete VISTA objective and architecture. The four variants use the same data splits, optimization budget, checkpoint criterion, and shared encoder settings; only the stated components are changed.

\noindent\textbf{Identification of Harmful Incidences.}
This study tests whether the risk $r_{ve}$ of \method{} is high where an
incidence hurts prediction. All risks come from trained \method{} models under
the five-shot protocol with ten validation vertices per class. Harm is measured by
the local loss $\ell_e$ of Appendix~\ref{app:cih}, computed on the
test vertices $\mathcal T_e$ of the original hyperedge, and test labels are used
only for this offline measurement. The reference score is the feature distance,
the cosine distance between the feature of $v$ and the mean feature of the
other members of $e$. Each score is evaluated by the area under the receiver
operating characteristic curve (AUROC) for a binary harm label.

\noindent\textbf{Added Memberships.}
On Cora, CiteSeer, Coauthor-DBLP, and Cora-ML-Cite, we sample 64 hyperedges of
size at least two that contain test vertices. For each hyperedge $e$, we draw
eight vertices outside $e$ from one bin of $\lfloor\log_2|\mathcal E(u)|\rfloor$ and of
the cosine distance to the mean feature of $e$, with bin width 0.05, so the eight
candidates of a hyperedge share both bins. Each candidate $u$
is added alone, and four \method{} models trained on different splits score the
new incidence $(u,e)$ by its risk. The harm of the addition is
\begin{equation}
\Delta\ell^{\mathrm{add}}_{ue}=\ell_e\big(\mathcal G\cup\{(u,e)\}\big)-\ell_e(\mathcal G),
\end{equation}
averaged over the base propagation paths of two other \method{} models, so no
model evaluates the incidences it scores. An addition is harmful when
$\Delta\ell^{\mathrm{add}}_{ue}>10^{-6}$. All risks are stored before the test labels are read.

\noindent\textbf{Observed Incidences.}
On all seven datasets, we train \method{} on 20 splits and sample 512 observed
incidences per split. For an incidence $(v,e)$, we keep all other risks fixed
and compare the local loss at $r_{ve}=0$ with the loss at $r_{ve}=1$ (full
attenuation) and at the learned risk $\hat r_{ve}$ (learned attenuation):
\begin{align}
U^{\mathrm{full}}_{ve}&=\ell_e\big|_{r_{ve}=0}-\ell_e\big|_{r_{ve}=1},\\
U^{\mathrm{learn}}_{ve}&=\ell_e\big|_{r_{ve}=0}-\ell_e\big|_{r_{ve}=\hat r_{ve}}.
\end{align}
The attenuation helps when the difference exceeds $10^{-6}$, and each AUROC is averaged over
the 20 splits.

\begin{table}[!htbp]
\centering
\scriptsize
\caption{AUROC of the risk and the feature distance for identifying harmful
incidences. Added: memberships added to sampled hyperedges, averaged over four
models. Full and Learned: observed incidences under full and learned
attenuation, averaged over 20 splits. The higher score of each pair is bold.}
\label{tab:harm-identification}
\setlength{\tabcolsep}{3.2pt}
\resizebox{\columnwidth}{!}{%
\begin{tabular}{lcccccc}
\toprule
& \multicolumn{2}{c}{Added} & \multicolumn{2}{c}{Full} & \multicolumn{2}{c}{Learned} \\
\cmidrule(lr){2-3}\cmidrule(lr){4-5}\cmidrule(lr){6-7}
Dataset & Risk & Feature & Risk & Feature & Risk & Feature \\
\midrule
Cora          & \textbf{0.5913} & 0.5731 & \textbf{0.5639} & 0.5180 & \textbf{0.5951} & 0.5327 \\
CiteSeer      & \textbf{0.5014} & 0.4686 & 0.4788 & \textbf{0.4997} & 0.5234 & \textbf{0.5286} \\
PubMed        & -- & -- & 0.5097 & \textbf{0.5376} & 0.5488 & \textbf{0.5786} \\
Coauthor-Cora & -- & -- & \textbf{0.5632} & 0.5460 & \textbf{0.6039} & 0.5843 \\
Coauthor-DBLP & \textbf{0.7474} & 0.6000 & \textbf{0.5949} & 0.5363 & \textbf{0.6270} & 0.5535 \\
Cora-ML-Cite  & 0.5354 & \textbf{0.5591} & \textbf{0.6036} & 0.5047 & \textbf{0.6559} & 0.5408 \\
DBLP-Cite     & -- & -- & \textbf{0.5017} & 0.4876 & \textbf{0.5896} & 0.5630 \\
\bottomrule
\end{tabular}%
}
\end{table}

Table~\ref{tab:harm-identification} reports the results. With added
memberships, the risk exceeds the feature distance on Cora, CiteSeer, and
Coauthor-DBLP. On Coauthor-DBLP, the four models reach AUROCs of 0.7295,
0.7681, 0.7520, and 0.7399, and the gain of 0.1474 over the feature distance has
a 98.75\% interval of $[0.0482,0.2817]$ under 1,000 bootstrap resamples of
hyperedges, where the level corrects for the four graphs. On the observed
hypergraphs, the risk exceeds the feature distance under both attenuations on
Cora, Coauthor-Cora, Coauthor-DBLP, Cora-ML-Cite, and DBLP-Cite. On Cora,
Coauthor-DBLP, and Cora-ML-Cite, it exceeds both the chance level 0.5 and the
feature distance under both attenuations in paired sign flip tests over the 20
splits, with Holm correction across all 28 comparisons ($p<0.05$). The largest
gain, 0.1151 on Cora-ML-Cite under learned attenuation, has a 95\% paired interval
of $[0.0920,0.1382]$.

\subsection{Robustness to Incidence Perturbations}
\label{app:robustness-details}

At test time, \method{} is evaluated on frozen encoders under random and
adversarial incidence rewiring. At $30\%$ random rewiring, the
performance drop is reduced from 4.42 to 1.98 points, a $55.2\%$ reduction.
At $20\%$ adversarial rewiring, the drop is reduced from 4.63 to 2.46 points, a
$46.9\%$ reduction. The complete perturbation protocol and breakdown
per dataset follow below.

This robustness experiment directly evaluates whether the risk-conditioned encoder remains stable when a copy of the full observed hypergraph used at test time contains rewired incidences. Raw and \method{} are first trained independently on the clean hypergraph. After training, both models are frozen, and a copy of the full observed hypergraph is perturbed only for inference at test time without any additional optimization. This protocol isolates robustness to structural changes from augmentation during training.

We consider two strategies for incidence rewiring. Both draw pairs of observed incidences $(v,e)$ and $(v',e')$ uniformly at random from $\mathcal I$ and swap their vertex endpoints, producing $(v',e)$ and $(v,e')$. A swap is accepted only when $v\neq v'$, $e\neq e'$, neither new membership already exists, and neither incidence belongs to an earlier accepted swap. At rewiring ratio $p$, swaps are accepted until $\lfloor p|\mathcal I|\rfloor$ incidences, rounded down to an even number, have changed. The operation preserves the total number of incidences, every vertex incidence degree, and every hyperedge size, while changing hyperedge membership. \emph{Random rewiring} accepts every valid swap and is evaluated at $0\%$, $5\%$, $10\%$, $20\%$, and $30\%$. \emph{Adversarial rewiring} additionally requires that the label of $v'$ differs from the majority label of $e$ and that the label of $v$ differs from the majority label of $e'$, with majority labels computed on the clean hypergraph, so every accepted swap creates two class-conflicting memberships. It is evaluated at $0\%$, $5\%$, $10\%$, and $20\%$. The labels are used only by this offline perturbation generator and are never provided to the evaluated models. Each perturbation seed is derived from the training seed, the ratio, and the strategy, and the achieved ratios match the requested ratios to within $0.06$ percentage points.

Because \method{} already achieves higher clean accuracy than Raw, robustness is measured by the degradation relative to each model's own clean performance:
\begin{equation}
\begin{aligned}
\mathrm{Drop}(p)
&=\mathrm{Acc}(0)-\mathrm{Acc}(p),\\
\mathrm{DropReduction}(p)
&=\mathrm{Drop}_{\mathrm{Raw}}(p)-\mathrm{Drop}_{\mathrm{VISTA}}(p),
\end{aligned}
\label{eq:e5-drop}
\end{equation}
where $p$ is the rewiring ratio and $\mathrm{Acc}$ and $\mathrm{Drop}$ are computed for each model. Reported reductions are computed from the unrounded accuracies. A positive DropReduction means that \method{} loses fewer accuracy points than Raw under the same structural perturbation.

Table~4 of the main paper reports the drops averaged over seven datasets, and Table~\ref{tab:e5-random-dataset} reports the drops per dataset at $30\%$ random rewiring.

\begin{table}[!htbp]
\centering
\scriptsize
\caption{Accuracy drops per dataset at $30\%$ random incidence rewiring. Reduction is Raw Drop minus VISTA Drop.}
\label{tab:e5-random-dataset}
\setlength{\tabcolsep}{3.8pt}
\begin{tabular}{lccc}
\toprule
Dataset & Raw Drop & VISTA Drop & Reduction \\
\midrule
Cora & 3.50 & 0.85 & 2.64 \\
CiteSeer & 1.61 & 0.61 & 1.00 \\
PubMed & 0.18 & $-0.05$ & 0.23 \\
Coauthor-Cora & 5.52 & 2.82 & 2.70 \\
Coauthor-DBLP & 9.50 & 4.58 & 4.92 \\
Cora-ML-Cite & 3.18 & 0.53 & 2.64 \\
DBLP-Cite & 7.49 & 4.52 & 2.97 \\
\bottomrule
\end{tabular}
\end{table}

Adversarial rewiring produces a stronger, directionally constructed perturbation that differs from the random synthetic corruption used during training. At $20\%$ adversarial rewiring, Raw loses 4.63 points and \method{} loses 2.46 points, reducing the degradation by 2.17 points, or 46.9\%. The results per dataset in Table~\ref{tab:e5-random-dataset} show positive DropReduction on all seven datasets under $30\%$ random rewiring. The largest absolute reduction occurs on Coauthor-DBLP, where the drop decreases from 9.50 to 4.58 points. On Cora-ML-Cite, \method{} limits the drop to 0.53 points compared with 3.18 points for Raw. Across these tested perturbations, incidence diagnosis and risk-conditioned propagation yield smaller accuracy drops than Raw under both random and adversarial rewiring.

\subsection{Hyperparameter Sensitivity}
\label{app:sensitivity-full}

We retrain \method{} for each setting on the five splits used in the main five-shot experiment. Each sweep varies one cap and holds the other at its default. Both sweeps share the same runs at $(\omega_{\max},\eta_{\max})=(0.25,0.35)$. We use the same 10\% corruption rate and limit changes to 4{,}096 incidences per epoch. Figure~4 shows five datasets. Tables~\ref{tab:sensitivity_dual_beta} and~\ref{tab:sensitivity_blend} report all eight.

\noindent\textbf{Dual Fusion Cap.}
Across $\omega_{\max}\in[0.05,0.50]$, the eight-dataset average ranges from 68.50\% to 68.79\%. The settings 0.10 and 0.20 both give 68.79\% after rounding, compared with 68.50\% at the default of 0.25.

\begin{table}[!htbp]
\centering
\scriptsize
\caption{Sensitivity to the Dual fusion cap
$\omega_{\max}$ under the five-shot setting.
Test accuracy (\%) is the mean $\pm$ population standard deviation over five seeds. Bold marks the highest rounded mean in each row and $\dagger$ marks the default.}
\label{tab:sensitivity_dual_beta}
\setlength{\tabcolsep}{4.0pt}
\resizebox{\columnwidth}{!}{%
\begin{tabular}{lcccccc}
\toprule
Dataset
& $0.05$
& $0.10$
& $0.20$
& $0.25^{\dagger}$
& $0.35$
& $0.50$ \\
\midrule
Cora
& $59.99{\pm}11.22$
& $60.25{\pm}11.12$
& $60.25{\pm}11.14$
& $60.18{\pm}11.14$
& $60.31{\pm}11.19$
& $\mathbf{60.43{\pm}11.30}$ \\

CiteSeer
& $50.65{\pm}4.52$
& $50.30{\pm}4.69$
& $50.38{\pm}4.72$
& $50.74{\pm}4.36$
& $50.22{\pm}4.59$
& $\mathbf{50.81{\pm}4.64}$ \\

PubMed
& $\mathbf{60.63{\pm}5.86}$
& $\mathbf{60.63{\pm}5.86}$
& $\mathbf{60.63{\pm}5.85}$
& $60.62{\pm}5.86$
& $\mathbf{60.63{\pm}5.86}$
& $60.62{\pm}5.85$ \\

Coauthor-Cora
& $66.38{\pm}7.77$
& $66.44{\pm}7.66$
& $66.42{\pm}7.66$
& $66.38{\pm}7.76$
& $66.42{\pm}7.73$
& $\mathbf{66.45{\pm}7.73}$ \\

Coauthor-DBLP
& $80.67{\pm}2.43$
& $80.67{\pm}2.43$
& $81.07{\pm}2.58$
& $80.67{\pm}2.43$
& $80.67{\pm}2.43$
& $\mathbf{81.43{\pm}2.91}$ \\

Cora-ML-Cite
& $63.92{\pm}4.01$
& $\mathbf{65.79{\pm}4.46}$
& $65.34{\pm}4.17$
& $63.26{\pm}4.37$
& $65.63{\pm}4.33$
& $64.21{\pm}5.17$ \\

DBLP-Cite
& $69.22{\pm}6.47$
& $69.22{\pm}6.48$
& $\mathbf{69.25{\pm}6.48}$
& $69.15{\pm}6.49$
& $69.22{\pm}6.47$
& $69.24{\pm}6.48$ \\

ModelNet40
& $\mathbf{97.00{\pm}0.22}$
& $\mathbf{97.00{\pm}0.22}$
& $\mathbf{97.00{\pm}0.22}$
& $\mathbf{97.00{\pm}0.22}$
& $\mathbf{97.00{\pm}0.22}$
& $\mathbf{97.00{\pm}0.22}$ \\

\midrule
Average
& $68.56$
& $\mathbf{68.79}$
& $\mathbf{68.79}$
& $68.50$
& $68.76$
& $68.77$ \\
\bottomrule
\end{tabular}%
}
\end{table}

\noindent\textbf{Base--Repair Fusion Cap.}
Across $\eta_{\max}\in[0.10,0.60]$, the eight-dataset average ranges from 68.37\% to 68.70\%. The default of 0.35 yields 68.50\%, compared with 68.70\% at 0.20.

\begin{table}[!htbp]
\centering
\scriptsize
\caption{Sensitivity to the Base--Repair fusion cap
$\eta_{\max}$ under the five-shot setting.
Test accuracy (\%) is the mean $\pm$ population standard deviation over five seeds. Bold marks the highest rounded mean in each row and $\dagger$ marks the default.}
\label{tab:sensitivity_blend}
\setlength{\tabcolsep}{4.0pt}
\resizebox{\columnwidth}{!}{%
\begin{tabular}{lcccccc}
\toprule
Dataset
& $0.10$
& $0.20$
& $0.30$
& $0.35^{\dagger}$
& $0.50$
& $0.60$ \\
\midrule
Cora
& $59.98{\pm}11.21$
& $60.22{\pm}11.16$
& $59.97{\pm}11.19$
& $60.18{\pm}11.14$
& $60.35{\pm}11.32$
& $\mathbf{60.41{\pm}11.29}$ \\

CiteSeer
& $50.60{\pm}4.33$
& $50.36{\pm}4.72$
& $50.66{\pm}4.36$
& $\mathbf{50.74{\pm}4.36}$
& $50.60{\pm}4.11$
& $50.42{\pm}4.89$ \\

PubMed
& $\mathbf{60.63{\pm}5.85}$
& $\mathbf{60.63{\pm}5.86}$
& $60.62{\pm}5.85$
& $60.62{\pm}5.86$
& $60.09{\pm}5.63$
& $60.09{\pm}5.62$ \\

Coauthor-Cora
& $66.25{\pm}7.87$
& $\mathbf{66.75{\pm}7.85}$
& $66.36{\pm}7.74$
& $66.38{\pm}7.76$
& $66.36{\pm}7.78$
& $66.36{\pm}7.76$ \\

Coauthor-DBLP
& $\mathbf{81.44{\pm}2.80}$
& $81.42{\pm}2.90$
& $81.41{\pm}2.87$
& $80.67{\pm}2.43$
& $80.67{\pm}2.48$
& $80.63{\pm}2.51$ \\

Cora-ML-Cite
& $\mathbf{64.21{\pm}3.16}$
& $63.98{\pm}4.02$
& $63.92{\pm}4.00$
& $63.26{\pm}4.37$
& $64.12{\pm}4.60$
& $62.29{\pm}3.70$ \\

DBLP-Cite
& $67.92{\pm}7.05$
& $69.23{\pm}6.47$
& $69.19{\pm}6.48$
& $69.15{\pm}6.49$
& $69.21{\pm}6.46$
& $\mathbf{69.86{\pm}6.36}$ \\

ModelNet40
& $\mathbf{97.00{\pm}0.23}$
& $\mathbf{97.00{\pm}0.22}$
& $\mathbf{97.00{\pm}0.23}$
& $\mathbf{97.00{\pm}0.22}$
& $\mathbf{97.00{\pm}0.22}$
& $96.92{\pm}0.24$ \\

\midrule
Average
& $68.50$
& $\mathbf{68.70}$
& $68.64$
& $68.50$
& $68.55$
& $68.37$ \\
\bottomrule
\end{tabular}%
}
\end{table}

\subsection{Efficiency Analysis}
\label{app:efficiency}

\noindent\textbf{Time and Memory Complexity.}
Let $d_h$ be the hidden dimension. One sparse vertex--hyperedge--vertex pass requires $O(|\mathcal I|d_h)$ aggregation work in addition to feature transformations. Cached hyperedge and vertex sums compute the Primal and Dual contexts in $O(|\mathcal I|d_h)$ time. Applied per incidence, the diagnostic multilayer perceptrons (MLPs) and pair descriptors require $O(|\mathcal I|d_h^2)$ work, and the corrective path adds sparse V2E--E2V passes plus scalar credibility and mass operations. In the implementation, each forward pass evaluates the base attention three times and the diagnosis and corrective path twice, one repair evaluation being unused; the training step adds a third diagnosis and repair evaluation on the corrupted graph. These are constant factors. Because hidden activations per incidence are kept for backpropagation, the training memory is $O((N+M+|\mathcal I|)d_h)$. No dense $N\times M$ incidence matrix or iterative topology reconstruction is required.

\noindent\textbf{Reproducibility Configuration.}
All experiments are carried out on an NVIDIA GeForce RTX 3090 GPU to maintain consistent computational
conditions and reproducibility. Table~\ref{tab:confirmed-config} in Appendix~\ref{app:reproducibility} lists the hyperparameter configuration.

\end{document}